\pdfoutput=1
\documentclass[letterpaper]{article} %
\usepackage{aaai2027}  %
\usepackage[hyphens]{url}  %
\usepackage{graphicx} %
\usepackage{natbib}  %
\usepackage{caption} %
\usepackage{amsmath,amssymb,amsfonts}
\usepackage{nicefrac}
\usepackage{microtype}
\usepackage{dsfont}
\usepackage{multirow}
\usepackage{bm}
\usepackage{booktabs}
\usepackage[table]{xcolor}
\definecolor{ourscol}{gray}{0.92}

\newcommand{\mathbbm}[1]{\mathds{#1}}
\providecommand{\phantomsection}{}

\newcommand{\ours}{\textsc{PriorAdapt}}
\newcommand{\R}{\mathbb{R}}

\newcommand{\cL}{\mathcal{L}}

\newcommand{\MCD}{\mathrm{MCD}}

\title{\ours{}: A Design Space for Reliability-Aware Prior Conditioning in Medical Image Segmentation}
\author{
    Chengyin Li\textsuperscript{\rm 1}\corresponding,
    Qisheng He\textsuperscript{\rm 1},
    Doris N. Rusu\textsuperscript{\rm 1},
    Rafi Ibn Sultan\textsuperscript{\rm 2},
    Anna Lavrova\textsuperscript{\rm 1},
    Anthony Doemer\textsuperscript{\rm 1},\\
    Eric A. Mellon\textsuperscript{\rm 1,3,4},
    Dongxiao Zhu\textsuperscript{\rm 2,5},
    Kundan S. Thind\textsuperscript{\rm 1}\corresponding
}
\affiliations{
    \textsuperscript{\rm 1}Department of Radiation Oncology, Henry Ford Health, Detroit, MI, USA\\
    \textsuperscript{\rm 2}Department of Computer Science, Wayne State University, Detroit, MI, USA\\
    \textsuperscript{\rm 3}Henry Ford Health + Michigan State University Health Sciences, Detroit, MI, USA\\
    \textsuperscript{\rm 4}Department of Radiology, College of Human Medicine, Michigan State University, East Lansing, MI, USA\\
    \textsuperscript{\rm 5}Institute for AI and Data Science, Wayne State University, Detroit, MI, USA\\
    cli6@hfhs.org, kthind1@hfhs.org
}

\begin{document}
\maketitle

\begin{abstract}
Patient-specific mask priors are increasingly available in adaptive medical segmentation, but their deployment-time reliability is non-stationary: a prior may be accurate for one case and stale, misregistered, or absent for the next. This exposes a \emph{safety-floor problem} (prior conditioning can push accuracy below an image-only baseline when the prior is unreliable) that clean-prior evaluation does not reveal. We recast prior conditioning as a design problem and study \ours{}, a three-axis design space (entry point, gating granularity, and prior-pathway fallback / initialization) instantiated by three members: input-channel concatenation (\ours{}-CC), bottleneck dual-encoder fusion with a presence switch (\ours{}-BDE), and dense reliability-gated decoder fusion (\ours{}-DRG). Under a matched training budget across three adaptive-radiotherapy benchmarks, the best member depends on the prior's failure mode. Simple input fusion attains the best clean-prior Dice, most clearly on prior-rich benchmarks where the image-only baseline leaves headroom, yet falls below the image-only floor on $11$ of $15$ corruption cells ($4$ by more than one patient-level standard error), whereas the presence-aware members BDE and DRG show no meaningful floor violations. A cheap presence switch (BDE) is therefore the practical default, while per-voxel reliability gating (DRG) may be worth its added cost only when the prior is present yet locally wrong, where it matches rather than significantly beats the cheaper switch. \textbf{\textit{Code:}} \url{https://github.com/ChengyinLee/PriorAdapt}
\end{abstract}

\section{Introduction}
\label{sec:intro}

Adaptive medical segmentation increasingly occurs in settings where the current image is not the only available signal~\citep{henke2018phase,breto2023deep,wahid2024hnts}. In MR-guided radiotherapy, longitudinal tumor monitoring, and mid-treatment imaging, each new scan is often accompanied by a patient-specific mask prior from a previous fraction, a planning contour, or a registered pre-treatment image~\citep{breto2023deep,wahid2024hnts}. The clinical stakes are concrete: in one glioblastoma cohort on a 0.35\,T MR-Linac, treatment spanned 30 fractions over six weeks and manual contouring across the pre-treatment and daily scans required an estimated 15 to 31 clinician-hours per patient~\citep{breto2023deep}, motivating automatic and prior-assisted segmentation~\citep{cardenas2019advances}. Such a prior carries strong spatial context, but its reliability is not fixed: the same input channel may hold an accurate contour, a stale contour, a misregistered mask, or no useful information.

We study this variability as an empirical \emph{reliability-shift} problem, and it exposes a failure mode that clean-prior evaluation does not surface. Evidence from adjacent prior-conditioned settings shows that input coupling which helps under clean conditions can degrade under unreliable ones: imprecise prompts can substantially degrade SAM-style and 3D medical segmentation models, by an amount that depends on model, prompt type, target anatomy, and metric~\citep{gao2024desam,fan2025stable,chattopadhyay2026robustness}, and patient-specific fine-tuning improves clean-prior accuracy but does not specify behavior under absent or stale priors~\citep{kawula2025personalized,jiang2022patient}. We therefore evaluate against a \emph{safety-floor requirement}: prior conditioning should help when the prior is informative and should not meaningfully underperform image-only segmentation when it is unreliable. This is an empirical robustness property measured under controlled prior corruptions, not a formal guarantee; \emph{safety floor} throughout denotes this image-only robustness endpoint rather than clinical safety or formally verified behavior.

Existing segmentation families address only parts of this regime. Standard automatic segmenters process the current scan alone and do not condition on patient-specific mask priors~\citep{isensee2021nnu,isensee2024nnu,hatamizadeh2021swin,ma2024umamba}. Prompted and in-context models~\citep{kirillov2023segment,ma2024segment,du2024segvol} assume an intentional prompt at inference and degrade under imprecise prompts. Longitudinal methods are typically designed around reliable matched timepoints~\citep{rokuss2024temporal,zhao2024progressive}. Missing-modality fusion gates mainly on whether an input is present rather than on how locally reliable it is~\citep{havaei2016hemis,ding2021rfnet,zhang2022mmformer,liu2023m3ae}, and even region-aware variants do not gate against per-voxel agreement with the target. None of these lines directly addresses an optional mask prior whose reliability varies at deployment, which raises our central question: \emph{can prior-conditioned segmentation preserve clean-prior accuracy while remaining robust under non-stationary prior reliability?}

\begin{figure*}[t]
  \centering
  \includegraphics[width=0.9\textwidth]{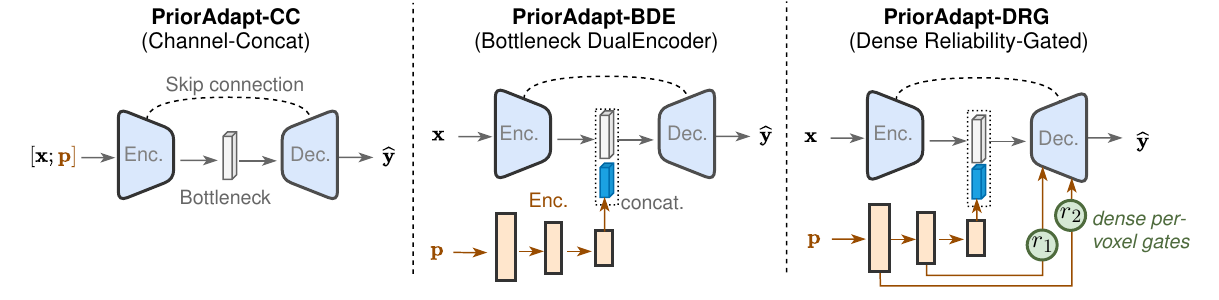}
  \caption{The three \ours{} family members. \emph{Left (CC):} the image encoder consumes $[\bm{x};\,\bm{p}]$ directly. \emph{Center (BDE):} a $\sim\!\nicefrac{1}{4}$-width prior encoder is fused at the bottleneck through an identity-initialized $1{\times}1{\times}1$ convolution gated by the presence indicator $m$ (partial fallback). \emph{Right (DRG):} BDE plus stage-0 8-token gated cross-attention and dense reliability-gated residual fusion at decoder stages 1 and 2, with per-voxel reliability gates $\bm{r}_l$, curriculum scale $\lambda(t)$, zero-initialized dense projections, low-bias gate biases, and absence-gated attention. Image pathway in blue, prior pathway in orange, gating in green.}
  \label{fig:method}
\end{figure*}

We study this question with \textbf{\ours{}}, a descriptive design-space study of reliability-aware prior conditioning. \ours{} organizes prior conditioning along three architectural axes (Figure~\ref{fig:method}): where the prior enters the network, how its contribution is gated, and how the prior pathway is suppressed at initialization or under absence. We instantiate three representative members: \ours{}-CC uses input-channel concatenation; \ours{}-BDE adds a lightweight prior encoder with bottleneck fusion and a presence switch; and \ours{}-DRG adds gated cross-attention and dense per-voxel reliability-gated decoder fusion. These axes systematize existing mechanisms, including input concatenation, presence gating, and zero-initialized residual fusion in the sense of ControlNet~\citep{zhang2023controlnet}, into comparable coordinates. Two boundaries frame the interpretation. First, CC, BDE, and DRG are representative configurations in this space, not a controlled factorial isolation of individual axes. Second, the primary comparison also differs in prior-exposure policy, because BDE and DRG see corrupted priors during training while CC does not, so it bundles architecture with training exposure. We therefore read the study as a descriptive comparison against an explicit image-only reference, not as a causal attribution to any single design choice.

\textbf{Contributions.}
We (i) formulate optional mask-prior conditioning as a reliability-shift problem, evaluated against a separately trained image-only reference; (ii) organize it into a three-axis descriptive design space (entry point, gating granularity, prior-pathway fallback) with three recipes, \ours{}-CC, \ours{}-BDE, and \ours{}-DRG; (iii) provide a matched, corruption-sweep comparison across three adaptive-radiotherapy benchmarks, against adapted prior-conditioning baselines and an image-only nnU-Net reference, with patient-clustered uncertainty; and (iv) distill a failure-mode design rule: CC maximizes clean-prior accuracy, the cheap presence switch (BDE) is the low-cost default with no meaningful floor violations, and dense gating (DRG) matches rather than significantly beats it, helping only for present-yet-locally-wrong priors.

\section{Related Work}
\label{sec:related}

\textbf{Automatic, prompted, and longitudinal segmentation.}
Standard automatic segmenters, from U-Net and nnU-Net~\citep{ronneberger2015unet, isensee2021nnu, isensee2024nnu} to transformer and state-space backbones~\citep{hatamizadeh2021swin, shaker2024unetr++, ma2024umamba}, consume a single scan and do not use patient-specific priors. Promptable and in-context systems~\citep{kirillov2023segment, ma2024segment, wang2024sammed3d, wong2024scribbleprompt, butoi2023universeg, du2024segvol} use auxiliary information but assume an intentional prompt at inference. Longitudinal segmenters exploit paired features, recurrent state, or cross-image attention~\citep{rokuss2024temporal, tie2024lasnet, zhao2024progressive}, and video-object-segmentation propagates a reference mask via space-time memory~\citep{oh2019stm, cheng2022xmem}, conditioning on a previously segmented mask that can drift over time. Patient-specific fine-tuning~\citep{kawula2025personalized, jiang2022patient}, atlas or registration methods~\citep{cabezas2011review, dalca2019unsupervised, heimann2009statistical}, and prior-conditioned longitudinal and adaptive-radiotherapy models~\citep{kachele2025enhanced, kolenbrander2025comparison, kirchhoff2025promptable, kirchhoff2026exploiting} likewise reuse prior information. These settings typically assume the auxiliary signal is intentionally provided or reliably matched, whereas we treat a mask prior as optional and potentially wrong at deployment.

\textbf{Missing-modality and reliability-aware fusion.}
The closest lineage is missing-modality and uncertainty-aware fusion. HeMIS~\citep{havaei2016hemis}, RFNet~\citep{ding2021rfnet}, mmFormer~\citep{zhang2022mmformer}, M3AE~\citep{liu2023m3ae}, and SimMLM~\citep{li2025simmlm} handle missing modalities through mechanisms such as statistical feature aggregation, region-aware fusion, masked representation learning, and dynamic expert selection. Reliability-aware fusion learns modality-specific discounting or confidence signals~\citep{huang2024evidential}, and evidential segmentation estimates predictive uncertainty and calibration~\citep{zou2023devis}. Classical STAPLE label fusion estimates a voxelwise consensus with rater-level performance parameters~\citep{warfield2004staple}; DRG's gate $\bm{r}_l$ echoes this principle of spatially varying trust but does not implement STAPLE or estimate rater performance. An optional discrete mask prior differs from an imaging modality in that it can be present yet locally wrong, so a binary presence gate or a per-volume confidence can reject absence but cannot separate an aligned boundary from a shifted one. Our members reuse established components (input concatenation, a dual encoder, learned gating, cross-attention, and zero-initialized residual fusion); \ours{} organizes these along three axes and evaluates them against an image-only reference rather than proposing a new fusion primitive.

\textbf{Robustness under unreliable auxiliary information.}
Auxiliary inputs are not always dependable: prompt-conditioned models degrade under imprecise prompts~\citep{gao2024desam, fan2025stable}, and common-corruption benchmarks characterize sensitivity to input perturbations~\citep{hendrycks2019benchmarking}. Test-time adaptation~\citep{wang2021tent, sun2020test} is an orthogonal, inference-time route. Together these motivate comparing prior-conditioned behavior with an explicit image-only reference under a controlled prior-corruption sweep, the evaluation \ours{} adopts.

\section{Methodology}
\label{sec:method}

\textbf{Problem and target deployment behavior.}
Let $\bm{x} \in \R^{H \times W \times D \times C}$ be the current image and $\bm{y} \in \{0, \ldots, K\}^{H \times W \times D}$ the target segmentation with $K$ foreground classes. A prior-conditioned segmenter additionally receives an optional one-hot mask prior $\bm{p} \in \{0,1\}^{H \times W \times D \times K} \cup \{\bm{0}\}$, defined on the nnU-Net-preprocessed image grid and collapsed to $\bm{0}$ when absent, and predicts $\hat{\bm{y}} = f_\theta(\bm{x}, \bm{p})$. Conceptually, each prior has an unknown strength $s(\bm{p}, \bm{x}) \in [0,1]$, from absent or uninformative ($s=0$) to perfectly aligned and verified ($s=1$). We use this scalar only to describe deployment regimes (no prior, weak, medium, and strong) and not as an observed inference-time label.

The desired deployment behavior has two parts. First, an absent or unreliable prior should not reduce performance below a separately trained image-only model on the same case distribution. Second, stronger priors should, on average, improve performance. We do not claim exact monotonicity over arbitrary priors or losses. Instead, \ours{} studies architectural and training mechanisms that bias prior-conditioned models toward image-only behavior under absence and weak prior evidence, and we evaluate the realized safety-floor behavior empirically using case-macro foreground Dice under the corruption distribution in Section~\ref{sec:experiments}.

\textbf{Three design-space axes.}
\ours{} organizes prior conditioning along three architectural axes (Figure~\ref{fig:method}). \emph{Axis A (entry point)} specifies where the prior enters: input, bottleneck, or multiple decoder resolutions. \emph{Axis B (gating granularity)} specifies how prior contribution is modulated: no gate, a scalar gate, or dense per-voxel gates. \emph{Axis C (fallback and initialization)} specifies how explicit prior contributions are suppressed at initialization and/or under absent priors: none, bottleneck absence fallback, or dense-fusion safe initialization with absence-gated attention. The three evaluated points (CC, BDE, DRG) are coherent tuples in this space; we present them as a descriptive framework, not a fully isolated factorial, because they also differ in training-prior exposure (CC uses clean priors, while BDE and DRG add stochastic degradation; Section~\ref{sec:exp:protocols}).

\textbf{\ours{}-CC: Channel-Concat.} \emph{Tuple (input, none, none).} CC feeds the image and one-hot prior as input channels to the standard nnU-Net v2 encoder~\citep{isensee2021nnu, isensee2024nnu}. It has no separate prior pathway, presence indicator, or gate; relative to image-only nnU-Net it adds only the $K$ prior channels in the first convolution. CC is the simplest and most parameter-efficient family member, but also leaves prior rejection entirely to learned input filters.

\textbf{\ours{}-BDE: Bottleneck DualEncoder.} \emph{Tuple (bottleneck, none, partial).} A lightweight prior encoder mirrors the image encoder's strides and kernel sizes with reduced channel widths $C_l^{\mathrm{prior}} = \lceil C_l^{\mathrm{image}}/4 \rceil$, producing prior features $\{\bm{P}_l\}_{l=0}^{L}$ spatially aligned with the image-encoder skips. We define a per-volume presence indicator $m = \mathbbm{1}[\max_{h,w,d,k} |\bm{p}_{hwdk}| > 0] \in \{0, 1\}$, broadcast spatially. The deepest image and prior bottlenecks $\bm{F}_0$ and $\bm{P}_L$ are concatenated and projected back to $\bm{F}_0$'s dimensionality through an identity-initialized $1{\times}1{\times}1$ convolution $\mathrm{Conv}_1^{\mathrm{id}}$ (at $t{=}0$ this projection equals the identity on the image half and zero on the prior half). The presence indicator then selects between branches:
\begin{equation}
  \bm{F}'_0 \;=\; (1 - m)\cdot \bm{F}_0 \;+\; m \cdot \mathrm{Conv}_1^{\mathrm{id}}\!\left([\bm{F}_0;\, \bm{P}_L]\right).
  \label{eq:bde_residual}
\end{equation}
BDE has no learned reliability gate (Axis B = none) and no auxiliary reliability supervision; conditioning is hard on $m$, with the projection convolution learning whether and how to use the prior bottleneck. Eq.~\ref{eq:bde_residual} is also not scaled by a continuous curriculum $\lambda(t)$; BDE's only curriculum mechanism is the binary $m{=}0$ override during the initial warmup epochs (Section~\ref{sec:exp:protocols}), after which Eq.~\ref{eq:bde_residual} is in effect for the rest of training. The presence switch provides a \emph{partial} safe-init reduction: absent priors recover the image-only bottleneck exactly, but a present-yet-wrong prior is fed into $\mathrm{Conv}_1^{\mathrm{id}}$ and must be filtered out by its learned weights.

\phantomsection\label{sec:method:dense_fusion}\textbf{\ours{}-DRG: Dense Reliability-Gated.} \emph{Tuple (multi-resolution, dense per-voxel, dense-path safe initialization with absence-gated attention).} DRG inherits BDE's prior encoder and presence indicator. At decoder stage~0 (the bottleneck), it replaces BDE's concat-and-project fusion with 8-token global gated cross-attention: the deepest prior feature map is pooled to a $2{\times}2{\times}2$ grid, reshaped into tokens $\bm{T}_0$, and queried by $\bm{F}_0$ through a presence-gated attention block whose per-volume gate is multiplied by $m$. DRG also adds \emph{dense reliability-gated residual fusion} at decoder stages $l \in \{1, 2\}$. Let $\bm{F}_l$ denote the decoder feature at stage $l$ and $\bm{P}_l$ the prior-encoder feature aligned to decoder stage $l$'s resolution. The block first projects $\bm{P}_l$ to the decoder channel dimension via a zero-initialized $1{\times}1{\times}1$ convolution, $\bar{\bm{P}}_l = \mathrm{Conv}_{1}^{\mathrm{zero}}(\bm{P}_l)$, then predicts a dense per-voxel reliability map
\begin{equation}
  \textstyle \bm{r}_l = \sigma\big(\mathrm{Conv}_{1}(\phi(\mathrm{Conv}_{3}([\bm{F}_l ;\, \bar{\bm{P}}_l])))\big) \in [0, 1]^{H_l \times W_l \times D_l},
\end{equation}
where $\phi$ is leaky ReLU, $\sigma$ is the elementwise sigmoid, the $3{\times}3{\times}3$ convolution has hidden width $32$, and the final convolution's bias is initialized to $-2$ so $\bm{r}_l \approx 0.12$ at $t = 0$. The gated residual update is
\begin{equation}
  \bm{F}'_l \;=\; \bm{F}_l \;+\; \lambda(t) \cdot m \cdot \bm{r}_l \odot \bar{\bm{P}}_l, \qquad l \in \{1, 2\},
  \label{eq:dense_fusion}
\end{equation}
where $\lambda(t)\in[0,1]$ is a curriculum scale that ramps from $0$ to $1$ during training (schedule in Section~\ref{sec:exp:protocols}) and $\odot$ is elementwise multiplication. For the dense decoder stages, three mechanisms suppress prior contribution at initialization and under absence: $\bar{\bm{P}}_l \equiv 0$ at $t=0$ via the zero-init projection; bias-$-2$ initialization sets $\bm{r}_l \approx 0.12$ at $t=0$; and $m$ suppresses the residual under prior absence. The stage-0 attention block is also multiplied by $m$, but for present priors it is not an exact image-only identity at initialization. Thus DRG provides an explicit absence fallback and safe-initialized dense residual path, not a formal full-network identity guarantee. Because these parameters are unconstrained after training, below-floor behavior must be evaluated empirically.

\phantomsection\label{sec:method:rel_loss}\textbf{Reliability auxiliary regularizer (DRG only).}
DRG's stage-0 presence gate and stage-1,2 dense gates are weakly supervised by a training-time prior-to-label agreement target (Eq.~\ref{eq:agreement_target}) that is class-count-dependent and acts as a channel-agreement signal, not a calibrated reliability score. It is a regularizer, not a separate contribution, and the $0.1$ weight keeps segmentation loss as the primary signal. BDE has no learned gate and does not use this term. Let $\tilde{\bm{p}}$ denote the possibly degraded prior fed to the network. The agreement target is
\begin{equation}
  \begin{aligned}
  \bm{q} = \mathrm{AvgPool}_{3^3}\!\Big(1 - \tfrac{1}{K}\textstyle\sum_{k=1}^{K} |\tilde{\bm{p}}_{:,:,:,k} - \mathbbm{1}[\bm{y} = k]|\Big)\\
  \in [0, 1]^{H \times W \times D},
  \end{aligned}
  \label{eq:agreement_target}
\end{equation}
with $\bm{q} = \bm{0}$ whenever $m = 0$ or the prior was dropped, so a trivially-satisfied $\bm{g}_i \to 0$ provides no spurious signal. For the $G{=}3$ predicted gate maps $\{\bm{g}_i\}_{i=1}^{G}$ (the stage-0 presence gate and the stage-1,2 reliability maps $\bm{r}_1,\bm{r}_2$) at heterogeneous resolutions,
\begin{equation}
  \begin{aligned}
  \cL_{\mathrm{rel}} &= \tfrac{1}{G}\textstyle\sum_{i=1}^{G} \mathrm{MSE}\!\big(\bm{g}_i,\, \mathrm{Resize}(\bm{q},\, \mathrm{shape}(\bm{g}_i))\big),\\
  \cL &= \cL_{\mathrm{seg}} + 0.1\,\cL_{\mathrm{rel}},
  \end{aligned}
  \label{eq:total_loss}
\end{equation}
where $\mathrm{Resize}$ is trilinear interpolation. Removing $\cL_{\mathrm{rel}}$ costs $0.047$ Dice on HNTS and $0.0005$ on Pancreas (Table~\ref{tab:ablations}).

\phantomsection\label{sec:method:monotonic}\textbf{Approximating the safety floor (CC, BDE, DRG).}
The three members differ most clearly along Axes~B and~C. CC has no presence handling: a corrupted prior is fed directly into the input convolutions and can be ignored only if the network learns to do so. BDE provides a partial reduction (Eq.~\ref{eq:bde_residual}): $m=0$ selects the image-only branch exactly, while present-yet-wrong priors must be filtered by learned projection weights. DRG combines the presence mask with zero-init projections and low-bias dense gates. Stronger-prior improvement is encouraged empirically by stochastic prior exposure (BDE, DRG) and by the reliability auxiliary loss (DRG). \textbf{Empty vs.\ absent priors.} A clinically confirmed empty prior collapses to the same all-zero tensor as an absent one ($m{=}0$), so the family cannot exploit a confident ``no anatomy'' prior to suppress false positives; distinguishing the two would require an extra prior channel or per-volume label, which we leave to future work (Section~\ref{sec:limitations}).

\section{Experiments}
\label{sec:experiments}

\textbf{Research questions.}
We ask: (\textbf{RQ1}) How does clean-prior performance vary across \ours{} members and datasets? (\textbf{RQ2}) Which conditioning designs avoid meaningful degradation below the image-only reference under controlled prior corruptions? (\textbf{RQ3}) Does the clean-accuracy/robustness trade-off persist across patient partitions and after targeted DRG tuning in the small-cohort longitudinal setting?

\textbf{Datasets and splits.}
We use three fixed-split adaptive-radiotherapy benchmarks (Appendix~\ref{app:datasets}): two institutional datasets (\textbf{Pancreas}, \textbf{GBM}) and one public dataset (\textbf{HNTS}). Each is prepared as an nnU-Net v2 dataset with standard preprocessing and held-out patients or cases that are never used for model selection. \textbf{Pancreas} comprises 106 patients with five MR-guided adaptive-radiotherapy fractions each; targets are colon, duodenum, small bowel, and stomach, and previous-fraction masks supply optional priors for fractions $>1$. \textbf{HNTS} comprises the 150 labeled cases of HNTS-MRG 2024 Task~2~\citep{wahid2024hnts}, with mid-treatment MRI as the current image, GTVp and GTVn as targets, and a registered pre-treatment mask as the prior. \textbf{GBM} is a longitudinal glioblastoma benchmark of $32$ patients and $192$ MRI volumes, where previous-selected-fraction priors are clinically meaningful but often stale or weakly aligned as anatomy evolves. GBM uses a tuned plan (batch size 4, patch $96{\times}128{\times}128$, Dice-weighted loss; Table~\ref{tab:datasets}). At a patient's first longitudinal time point ($17$ of $85$ Pancreas cases, $6$ of $36$ GBM cases) no previous-fraction prior exists, so $p{=}0$ (which sets $m{=}0$ for BDE and DRG); these cases remain in every condition, so ``clean'' denotes the native uncorrupted condition and does not imply a prior is present for every case.

\textbf{Reference and family members.}
The matched comparison includes the three \ours{} family members plus an image-only nnU-Net reference. All share the underlying nnU-Net v2 backbone and differ in how they consume the prior mask (and, for BDE and DRG, in their training-time prior-exposure policy). The separately trained image-only model ignores the prior and serves as the empirical image-only reference for the corruption sweep. CC, BDE, and DRG correspond to the tuples defined in Section~\ref{sec:method}. For a training-distribution control, we also report \ours{}-CC$+$Stoch: the CC architecture trained with the stochastic policy used by BDE and DRG.

\phantomsection\label{sec:exp:protocols}\textbf{Training protocol.}
Every main-table method uses the same matched training schedule: AdamW with learning rate $3 \times 10^{-4}$ ($5 \times 10^{-4}$ for image-only and CC) and weight decay $10^{-4}$, cosine decay with $T_{\max}=150$ epochs and $\eta_{\min}=10^{-6}$, $250$ training and $20$ validation iterations per epoch, and twice the nnU-Net plan batch size. Loss is the standard nnU-Net v2 deep-supervised Dice + cross-entropy; preprocessing and intensity/spatial augmentation use nnU-Net v2 defaults. BDE and DRG additionally use stochastic prior exposure: each training sample has its prior \textbf{dropped} (probability $0.2$), \textbf{corrupted} (probability $0.3$; per-channel dilation or erosion with radius $\sim\mathcal{U}\{1,\dots,8\}$ then translation $\sim\mathcal{U}\{-10,\dots,10\}$ per axis), or used \textbf{clean} (probability $0.5$), while CC has no prior pathway and is trained with clean priors. DRG's fusion-scale curriculum $\lambda(t)$ for Eq.~\ref{eq:dense_fusion} ramps from $0$ to $1$ over warmup and ramp lengths $E_{\mathrm{warm}}=E_{\mathrm{ramp}}=\min(50,\lceil0.2E\rceil)=30$ epochs; during warmup $m=0$ is forced for BDE and DRG so optimization begins from the image-only pathway (BDE uses only this binary $m{=}0$ override, with no continuous $\lambda(t)$ ramp thereafter). The matched schedule is intentionally short relative to some published backbone recipes, but it fixes optimizer, schedule, and batch size so held-out differences mainly reflect conditioning design rather than training budget. Main training runs were executed on single NVIDIA H200 GPUs; typical runs took 5 to 9 wall-clock hours, with efficiency details in Appendix~\ref{app:efficiency}.

\textbf{Metrics.}
The primary metric is \emph{case-macro foreground Dice} (FG Dice): Dice is averaged over foreground classes within each held-out case, then across cases; we use ``FG Dice'' throughout. We also report HD95 in millimeters, excluding cases where prediction and reference are both empty, and per-class Dice in Appendix~\ref{app:perclass}. For RQ2, the primary robustness summary is the \emph{Mean Condition Dice} (MCD): for $R$ evaluated conditions $\{c_0,\dots,c_{R-1}\}$ ($c_0$ = clean) with mean foreground Dice $\bar{d}(c)$,
\begin{equation}
  \MCD \;=\; \frac{1}{R}\sum_{c=0}^{R-1} \bar{d}(c) \;\in\; [0, 1],
  \label{eq:audc}
\end{equation}
the average Dice over the clean plus corruption cells. MCD is an unweighted arithmetic mean over the evaluated clean and corruption conditions rather than an integral over an ordered severity axis, so its value depends on the chosen corruption menu and the per-condition cells remain the primary robustness evidence. Each corruption uses a single severity in the main tables; a three-severity sweep (Appendix~\ref{app:severity}) shows CC degrades more steeply as severity increases while BDE and DRG stay comparatively stable, supporting the overall robustness trend rather than a fixed member ordering at every severity. Splits are frozen across all experiments; the $\pm$ values in the main tables are single-run case-to-case standard deviations, and sensitivity to the partition is evaluated through additional pre-specified splits (Appendix~\ref{app:multisplit}).

\begin{table*}[t]
  \centering
  \renewcommand{\arraystretch}{0.92}
  \scriptsize
  \setlength{\tabcolsep}{2.5pt}

  \begin{tabular}{@{}clcccccc@{}}
    \toprule
    & & \multicolumn{2}{c}{\textbf{Pancreas}} & \multicolumn{2}{c}{\textbf{HNTS}} & \multicolumn{2}{c}{\textbf{GBM}} \\
    \cmidrule(lr){3-4} \cmidrule(lr){5-6} \cmidrule(lr){7-8}
    & \textbf{Method} & FG Dice $\uparrow$ & HD95 $\downarrow$ & FG Dice $\uparrow$ & HD95 $\downarrow$ & FG Dice $\uparrow$ & HD95 $\downarrow$ \\
    \midrule
    \multirow{2}{*}{\shortstack[l]{Image\\-only}}
      & nnU-Net (no prior, ref.) & $0.8860 \pm 0.030$ & $8.33 \pm 5.07$ & $0.3755 \pm 0.188$ & $42.25 \pm 22.12$ & $0.6536 \pm 0.284$ & $8.74 \pm 5.14$ \\
      & SwinUNETR~\citep{hatamizadeh2021swin} & $0.8660 \pm 0.033$ & $9.95 \pm 5.62$ & $0.3581 \pm 0.198$ & $38.96 \pm 24.05$ & $0.6055 \pm 0.321$ & $44.20 \pm 52.04$ \\
    \midrule
    \multirow{4}{*}{External}
      & HeMIS~\citep{havaei2016hemis} (adapted) & $0.8859 \pm 0.048$ & $8.36 \pm 4.35$ & $0.5995 \pm 0.161$ & $11.26 \pm 4.41$ & $0.6805 \pm 0.018$ & $10.72 \pm 0.37$ \\
      & mmFormer~\citep{zhang2022mmformer} (adapted) & $0.8862 \pm 0.048$ & $8.42 \pm 4.52$ & $0.5614 \pm 0.203$ & $16.75 \pm 6.52$ & $0.6393 \pm 0.025$ & $25.74 \pm 25.07$ \\
      & RFNet~\citep{ding2021rfnet} (adapted) & $0.8847 \pm 0.049$ & $8.58 \pm 4.50$ & $0.6060 \pm 0.150$ & $16.24 \pm 5.05$ & $0.6625 \pm 0.053$ & $7.87 \pm 1.70$ \\
      & DW-Adapter~\citep{rokuss2024temporal} (adapted) & $0.8853 \pm 0.048$ & $8.44 \pm 4.41$ & $0.6068 \pm 0.214$ & $18.35 \pm 7.83$ & $0.6906 \pm 0.035$ & $6.94 \pm 1.40$ \\
    \midrule
    \rowcolor{ourscol}
      & \ours{}-CC & $\bm{0.8889 \pm 0.030}$ & $8.51 \pm 7.95$ & $\bm{0.6478 \pm 0.186}$ & $\bm{5.44 \pm 4.72}$ & $\bm{0.8067 \pm 0.163}$ & $\bm{3.77 \pm 2.53}$ \\
      \rowcolor{ourscol}
      \emph{Ours} & \ours{}-BDE & $0.8872 \pm 0.028$ & $7.94 \pm 4.85$ & $0.5441 \pm 0.207$ & $17.53 \pm 21.42$ & $0.6648 \pm 0.228$ & $8.69 \pm 3.67$ \\
      \rowcolor{ourscol}
      & \ours{}-DRG & $0.8885 \pm 0.027$ & $\bm{7.84 \pm 4.79}$ & $0.6049 \pm 0.211$ & $16.62 \pm 21.10$ & $0.6943 \pm 0.242$ & $5.65 \pm 3.12$ \\
    \bottomrule
  \end{tabular}
  \caption{Held-out matched-schedule comparison under \emph{clean} priors. Cells: case-macro foreground Dice (mean $\pm$ std across cases) and HD95 in mm; \ours{} rows shaded, best per column in bold. Per-class Dice in Appendix~\ref{app:perclass}.}
  \label{tab:main_results}
\end{table*}

\begin{table*}[t]
  \centering
  \renewcommand{\arraystretch}{0.92}
  \footnotesize
  \setlength{\tabcolsep}{3pt}
  \begin{tabular}{@{}l ccc @{\hspace{9pt}} ccc @{\hspace{9pt}} ccc@{}}
    \toprule
    & \multicolumn{3}{c}{\textbf{Pancreas} (ref.\ $0.8860$)} & \multicolumn{3}{c}{\textbf{HNTS} (ref.\ $0.3755$)} & \multicolumn{3}{c}{\textbf{GBM} (ref.\ $0.6536$)} \\
    \cmidrule(lr){2-4} \cmidrule(lr){5-7} \cmidrule(lr){8-10}
    \textbf{Corruption} & \textbf{DRG} & \textbf{BDE} & \textbf{CC} & \textbf{DRG} & \textbf{BDE} & \textbf{CC} & \textbf{DRG} & \textbf{BDE} & \textbf{CC} \\
    \midrule
    Clean                        & $0.8885$ & $0.8872$ & $\bm{0.8889}$        & $0.6049$ & $0.5441$ & $\bm{0.6478}$        & $0.6943$        & $0.6648$ & $\bm{0.8067}$ \\
    Absence                      & $0.8853^{\dagger}$ & $\bm{0.8864}$ & $0.8808^{\dagger\dagger}$   & $\bm{0.4287}$ & $0.3745^{\dagger}$ & $0.1522^{\dagger\dagger}$ & $0.6187^{\dagger}$ & $\bm{0.6231^{\dagger}}$ & $0.6181^{\dagger}$ \\
    Shift ${\sim}10$\,mm         & $\bm{0.8876}$ & $0.8871$ & $0.8857^{\dagger}$            & $\bm{0.4783}$ & $0.4184$ & $0.3024^{\dagger\dagger}$ & $0.6274^{\dagger}$ & $\bm{0.6660}$ & $0.5501^{\dagger\dagger}$ \\
    Dilation, $r{=}8$            & $0.8860$ & $\bm{0.8867}$ & $0.8784^{\dagger\dagger}$ & $\bm{0.5544}$ & $0.5203$ & $0.4990$             & $0.6250^{\dagger}$ & $\bm{0.6643}$ & $0.6147^{\dagger}$ \\
    Erosion, $r{=}8$             & $0.8857^{\dagger}$ & $\bm{0.8869}$ & $0.8812^{\dagger\dagger}$   & $\bm{0.4137}$ & $0.3966$ & $0.1914^{\dagger\dagger}$ & $0.6173^{\dagger}$ & $\bm{0.6245^{\dagger}}$ & $0.5477^{\dagger\dagger}$ \\
    FG dropout $75\%$            & $\bm{0.8885}$ & $0.8872$ & $0.8867$             & $\bm{0.5461}$ & $0.5424$ & $0.4991$             & $0.6797$           & $0.6644$ & $\bm{0.7629}$ \\
    \midrule
    \rowcolor{ourscol}
    $\MCD$ over 6 rows          & $\bm{0.8869}$ & $\bm{0.8869}$ & $0.8836$        & $\bm{0.5044}$ & $0.4661$ & $0.3820$        & $0.6437$           & $\bm{0.6512}$ & $0.6500$ \\
    \rowcolor{ourscol}
    Strict floor viol.\ (of 5)   & 2 & \textbf{0} & 4                & \textbf{0} & 1 & 3                & 4                  & \textbf{2} & 4 \\
    \rowcolor{ourscol}
    Meaningful viol.\ ($>1\,\mathrm{SE}_n$) & \textbf{0} & \textbf{0} & 3                & \textbf{0} & \textbf{0} & 3                & \textbf{0}         & \textbf{0} & 2 \\
    \bottomrule
  \end{tabular}
  \caption{PriorAdapt-family robustness under five inference-time prior corruptions. Cells are case-macro foreground Dice; ``ref.'' is the separately trained image-only reference for that dataset. $\MCD$ is the arithmetic mean of the clean row and the five corruption rows. Bold marks the best family member per dataset within each row. $^{\dagger}$ denotes any below-floor drop; $^{\dagger\dagger}$ denotes a drop larger than one case-level SE (Pancreas $0.003$ at $n{=}85$ cases, HNTS $0.039$ at $n{=}23$, GBM $0.047$ at $n{=}36$). Headline meaningful-violation counts in the text use the patient-level $\mathrm{SE}_p$ (Appendix~\ref{app:stat_resolution}); the $\dagger\dagger$ marks here use the more permissive case-level $\mathrm{SE}_n$.}
  \label{tab:robustness}
\end{table*}

\section{Results and Discussion}
\label{sec:results}

All results in Tables~\ref{tab:main_results} and~\ref{tab:robustness} are held-out test numbers under the matched training protocol; Figure~\ref{fig:qualitative_clean} shows representative held-out segmentations. Per-class Dice appears in Appendix~\ref{app:perclass}.

\begin{figure}[t]
  \centering
  \includegraphics[width=\columnwidth]{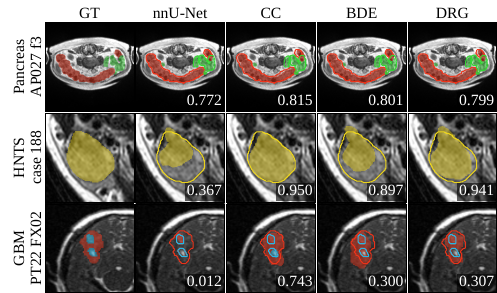}
  \caption{Qualitative comparison on held-out test cases under \emph{clean} priors. Columns: GT overlay, then predictions from image-only nnU-Net, \ours{}-CC, BDE, and DRG (per-case Dice annotated). Colors: red $=$ Pancreas colon / HNTS GTVp / GBM Tumor; yellow $=$ Pancreas duodenum / HNTS GTVn; green $=$ Pancreas small bowel; cyan $=$ Pancreas stomach / GBM Cavity. Corruption-regime examples in Appendix~\ref{app:qualitative_corrupted}.}
  \label{fig:qualitative_clean}
\end{figure}

\textbf{Clean-prior performance (RQ1).}
Table~\ref{tab:main_results} reports the clean-prior comparison: CC $>$ DRG $>$ BDE in Dice on all three datasets, while the size of the gains is dataset-dependent. On Pancreas the image-only baseline is near ceiling and every prior-conditioned method lands within ${\sim}0.005$ Dice of it (DRG best HD95, $7.84$\,mm). On HNTS, where the image-only baseline is weak, every prior-conditioned method improves it substantially; on GBM the change ranges from $-0.014$ (mmFormer) to $+0.153$ (CC). CC attains the highest clean Dice ($0.6478$ on HNTS, $0.8067$ on GBM), exceeding DRG by $0.043$ and $0.112$ respectively.

Clean-prior accuracy alone thus favors simple input fusion on prior-rich benchmarks, but the HNTS margin is modest relative to case-to-case variation (CC exceeds DRG by $0.043$ Dice, with case-level standard deviations of $0.186$ and $0.211$), so it should not be read as robust dominance, and the corruption results below show this clean advantage does not imply reliability under degraded priors. DRG exceeds BDE in clean Dice on all three benchmarks; component ablations suggest the dense decoder fusion DRG adds at stages 1 and 2 contributes substantially, though the comparison does not isolate its effect from differences in the bottleneck operator and other DRG components (Table~\ref{tab:ablations}).

\begin{figure*}[!t]
  \centering
  \includegraphics[width=0.9\textwidth]{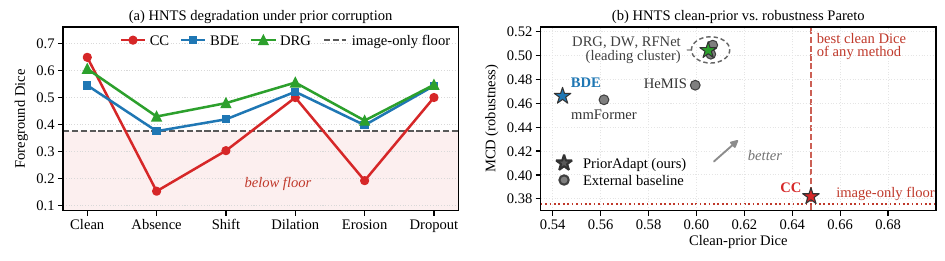}
  \caption{The safety-floor behavior on HNTS. \emph{(a)} Under the five inference-time prior corruptions, \ours{}-CC collapses far below the image-only floor (dashed) on absence, shift, and erosion, whereas \ours{}-BDE and \ours{}-DRG hold near or above it. \emph{(b)} Clean-prior Dice versus MCD (robustness): input-level CC buys clean accuracy at the cost of robustness (lower-right), while \ours{}-DRG, DW-Adapter, and RFNet occupy the favorable upper-right Pareto cluster.}
  \label{fig:results}
\end{figure*}

\textbf{Safety-floor robustness (RQ2).}
Table~\ref{tab:robustness} applies five inference-time prior corruptions to the same checkpoints (a prior-space analogue of common-corruption robustness benchmarks~\citep{hendrycks2019benchmarking}), and Figure~\ref{fig:results} visualizes the resulting HNTS degradation and clean-vs-robustness Pareto. The ranking changes: BDE and DRG have no meaningful floor violations across the 15 corruption cells, whereas CC falls below the image-only floor on $11$ of $15$ cells, $4$ of them meaningfully under the patient-level SE convention defined below. On HNTS, the DRG-vs-CC clean-plus-corruption MCD gap is $0.122$, the largest within-family MCD gap in the corruption sweep. We distinguish \emph{strict} violations (any drop below the image-only floor) from \emph{meaningful} ones (a drop exceeding one standard error). This one-standard-error rule is a descriptive threshold, not a formal non-inferiority test, so ``no meaningful violation'' indicates no degradation resolved under our sampling rather than proven equivalence. Because Pancreas and GBM have several correlated time-points per patient, we report all headline meaningful-violation counts using a \emph{patient-level} $\mathrm{SE}_p$ (Pancreas $0.007$, HNTS $0.039$, GBM $0.116$), while the per-cell $\dagger\dagger$ marks in the tables use the more permissive \emph{case-level} $\mathrm{SE}_n$ (Pancreas $0.003$, HNTS $0.039$, GBM $0.047$); at the patient-level SE, two of the three Pancreas case-level ``meaningful'' cells no longer exceed the descriptive one-SE threshold (Appendix~\ref{app:stat_resolution}).
\emph{Pancreas} (Axis C, little headroom): CC incurs $4$ strict and $3$ case-level meaningful violations ($1$ under $\mathrm{SE}_p$), BDE none, and DRG's two strict drops stay within $1$\,SE. \emph{HNTS} (present-yet-wrong): DRG edges BDE across the corruption cells ($+0.038$ MCD; Figure~\ref{fig:results}a) and CC collapses ($0.15$ on absence, $0.19$ on erosion). \emph{GBM} (small-cohort): BDE and DRG retain zero meaningful violations, whereas CC drops ${\sim}0.10$ Dice below floor under shift and erosion.

\textbf{Significance.} Paired one-sided Wilcoxon tests (patient-clustered; Appendix~\ref{app:stat_resolution}) support the robustness ranking: DRG's mean corruption Dice exceeds CC's on Pancreas ($p{=}0.010$) and HNTS ($p{=}1.3\times10^{-5}$), while on GBM it is directional but underpowered ($+0.015$ Dice, $p{=}0.22$). CC falls significantly below the floor on HNTS (absence $p{=}0.003$, erosion $p{=}0.006$) while BDE and DRG have no significantly below-floor cell on Pancreas or HNTS (GBM's six-patient tests resolve only sign-consistent drops inside $\mathrm{SE}_p$; Appendix~\ref{app:stat_resolution}). The DRG-vs-BDE gap is not significant on any benchmark ($p\geq0.15$), so the $+0.038$ HNTS MCD edge is a point estimate: BDE and DRG are adjacent safe points, not a strict ordering.

\textbf{Training-distribution control (RQ2).} Training CC with the BDE/DRG stochastic policy (CC+Stoch; Appendix~\ref{app:cc_stochpol}) narrows its corruption gap but costs clean-prior Dice, so architectural suppression of the prior pathway, not only training exposure, contributes to the corrupted-prior behavior.

\textbf{External baseline comparison.} We compare against SwinUNETR~\citep{hatamizadeh2021swin} as an image-only transformer reference, RFNet~\citep{ding2021rfnet} adapted to (image, prior), and a DW-Adapter based on Rokuss et al.~\citep{rokuss2024temporal} (Appendices~\ref{app:rfnet} and~\ref{app:dw}). SwinUNETR uses the same matched optimizer schedule. The main finding is a Pareto cluster rather than dominance (Figure~\ref{fig:results}b): \ours{}-DRG, RFNet, and DW-Adapter reach nearby matched-budget trade-offs, and on HNTS RFNet ties \ours{}-DRG's MCD within case-level noise, so no single reliability-aware design is uniquely best and the contribution is the failure-mode rule for \emph{which} mechanism to use rather than a claim of architectural dominance.
On GBM the prior-conditioning baselines occupy distinct Pareto points (DRG the highest clean Dice, RFNet the smallest clean-to-corruption drop, DW-Adapter between), while SwinUNETR trails image-only nnU-Net at the matched budget and is a backbone reference only (Table~\ref{tab:external_robustness}).

\textbf{Internal-component ablation of DRG.}
Within DRG, a per-component ablation (Pancreas and HNTS; Table~\ref{tab:ablations}) removes one component at a time. Removing dense fusion at stages 1 and 2 (retaining stage-0 attention) costs $0.170$ Dice on HNTS and $0.004$ on Pancreas; this variant nonetheless trails standalone BDE on HNTS ($0.435$ vs.\ $0.544$), so the per-voxel gate does not cleanly separate from BDE's stronger bottleneck operator. Removing stochastic prior exposure is the second-largest HNTS effect ($-0.142$), confirming that reliability mechanisms need training-time exposure to degraded priors. The auxiliary loss ($-0.047$) and curriculum ($-0.022$) matter mainly where gating is active. The same four ablations on GBM (Appendix~\ref{app:gbm_ablation}) confirm this ordering: removing the stochastic policy yields the highest clean Dice but the worst corruption gap ($-0.159$, near CC's $-0.188$), and removing dense fusion collapses the model to prior-invariant behavior, so the two components dominate the trade-off across benchmarks.

\textbf{Multi-split and tuning confirmation (RQ3).}
The pattern is stable across patient partitions on all three benchmarks. Across three pre-committed patient-level partitions (Appendix~\ref{app:multisplit}), the primary-split ranking reproduces in mean $\pm$ std: on GBM, CC $0.828\pm0.018$, DRG $0.710\pm0.014$, BDE $0.682\pm0.016$; on HNTS, CC leads clean Dice while DRG leads robustness MCD (above BDE and CC); and ceiling-saturated Pancreas clusters within the across-partition spread (Tables~\ref{tab:multisplit_d5} and~\ref{tab:multiseed_d1d2}). Eight single-axis DRG variants aimed at closing the GBM clean-prior gap produce only partial movement: several improve clean Dice, and some also improve the corruption gap relative to full DRG, but none matches CC's clean-prior Dice while preserving a clear robustness advantage (Appendix~\ref{app:d5opt}). This supports a Pareto-front interpretation rather than a simple tuning failure.

\begin{table}[!ht]
  \centering
  \small
  \setlength{\tabcolsep}{4pt}
  \renewcommand{\arraystretch}{0.95}
  \begin{tabular}{@{}lccc@{}}
    \toprule
    \textbf{Method} & \textbf{HNTS} & \textbf{HNTS} & \textbf{GBM} \\
     & MCD\,$\uparrow$ & strict viol.\,$\downarrow$ & MCD\,$\uparrow$ \\
    \midrule
    \ours{}-CC              & $0.382$ & $3$ & $0.650$ \\
    \quad $+$ Stoch policy  & $0.428$ & $1$ & $0.657$ \\
    \rowcolor{ourscol}
    \quad $+$ Stoch $+$ presence & $0.436$ & $2$ & $\bm{0.707}$ \\
    \ours{}-BDE             & $0.466$ & $1$ & $0.651$ \\
    \ours{}-DRG             & $\bm{0.504}$ & $\bm{0}$ & $0.644$ \\
    \bottomrule
  \end{tabular}
  \caption{\ours{}-CC with stochastic training alone ($+$ Stoch) and with stochastic training plus an explicit presence channel ($+$ Stoch $+$ presence); case-macro MCD, HNTS strict floor violations out of $5$. The presence channel adds little on HNTS but substantially improves GBM, indicating that stochastic exposure explains most of the HNTS gain while explicit presence primarily helps the absence-dominated GBM regime. Details in Appendix~\ref{app:ccpresence}.}
  \label{tab:ccpresence_main}
\end{table}

\textbf{What matters is the prior's failure mode.} Under prior \emph{absence} a presence switch suffices: on GBM a trivial presence channel added to CC matches or exceeds DRG and BDE at lower cost, beyond what the stochastic training policy alone provides (Table~\ref{tab:ccpresence_main}), so GBM \emph{bounds} the claim rather than supporting it, since the dense reliability machinery is unnecessary in a presence-dominated regime. Per-voxel reliability gating is only potentially worthwhile under present-yet-locally-wrong priors: on HNTS, CC collapses on shift and erosion while BDE and DRG hold the floor and DRG leads clean-plus-corruption MCD (matched by RFNet and DW-Adapter within case-level noise). Because BDE ties DRG within statistical noise at lower cost, we recommend BDE as a low-cost default in the regimes tested here, and DRG where present-yet-wrong priors are expected.

\phantomsection\label{sec:limitations}\textbf{Limitations and future work.}
\ours{} is evaluated with one-hot mask priors on three radiotherapy benchmarks, and absent and clinically empty priors are conflated. The synthetic corruptions overlap the training augmentations, so robustness may not transfer to real upstream failures or unseen shifts. DRG's gate is not calibrated, and the matched-policy controls do not isolate architecture from optimization or method-policy interactions. Future work should evaluate realistic failure distributions, calibrated reliability, and broader prior modalities (Appendix~\ref{app:limitations}).

\section{Conclusion}
\label{sec:conclusion}

We presented \ours{}, a design-space study of prior conditioning along three axes (entry point, gating granularity, prior-pathway fallback), instantiated by CC, BDE, and DRG. Its contributions are the graded-reliability problem formulation, the image-only safety floor, and a per-voxel reliability gate. The design choice follows the prior's failure mode: input concatenation maximizes clean-prior Dice, a presence switch (BDE) shows no meaningful floor violations at low cost and is the practical default, and per-voxel gating (DRG) may be worth its cost only under present-yet-locally-wrong priors. Degraded-prior reliability, not clean-prior accuracy alone, should be a primary evaluation endpoint.

\section*{Ethical Statement}
This is a retrospective study. The Pancreas and GBM cohorts are institutional MR-guided radiotherapy data, used under Institutional Review Board approval; they cannot be released publicly. HNTS is the public HNTS-MRG 2024 training set~\citep{wahid2024hnts}, used under its CC BY-NC 4.0 licence. No model in this study was used for patient care.

\section*{Acknowledgments}
This paper was supported in part by the U.S. National Science Foundation (NSF) under Award Number 2504264 and by the National Institutes of Health (NIH) under Award Numbers R61EY037504 and R37CA262510 (National Cancer Institute). This work also used resources provided through the National Artificial Intelligence Research Resource (NAIRR) Pilot under Project NAIRR260014.

{\small
\bibliography{references}
}

\clearpage
\appendix
\setcounter{table}{0}\renewcommand{\thetable}{S\arabic{table}}
\setcounter{figure}{0}\renewcommand{\thefigure}{S\arabic{figure}}
\section*{Technical Appendix}
This extended version of the AAAI-27 paper keeps the camera-ready main text unchanged, apart from pointers to the appendices, and adds the technical appendix. The appendices below give the benchmark definitions, per-class and multi-split results, ablations, controls, efficiency measurements, the external-baseline adaptations, and the statistical analysis referred to in the main text. Appendices~\ref{app:prior_asis} to~\ref{app:hd95} report further analyses: the prior copied as the prediction, a 1000-epoch training budget, per-cell results of the CC controls, and HD95 under corruption. Tables and figures here are numbered S1, S2, \ldots

\section{A Motivating Example}
\label{app:motivation}

\begin{figure*}[t]
  \centering
  \includegraphics[width=\textwidth]{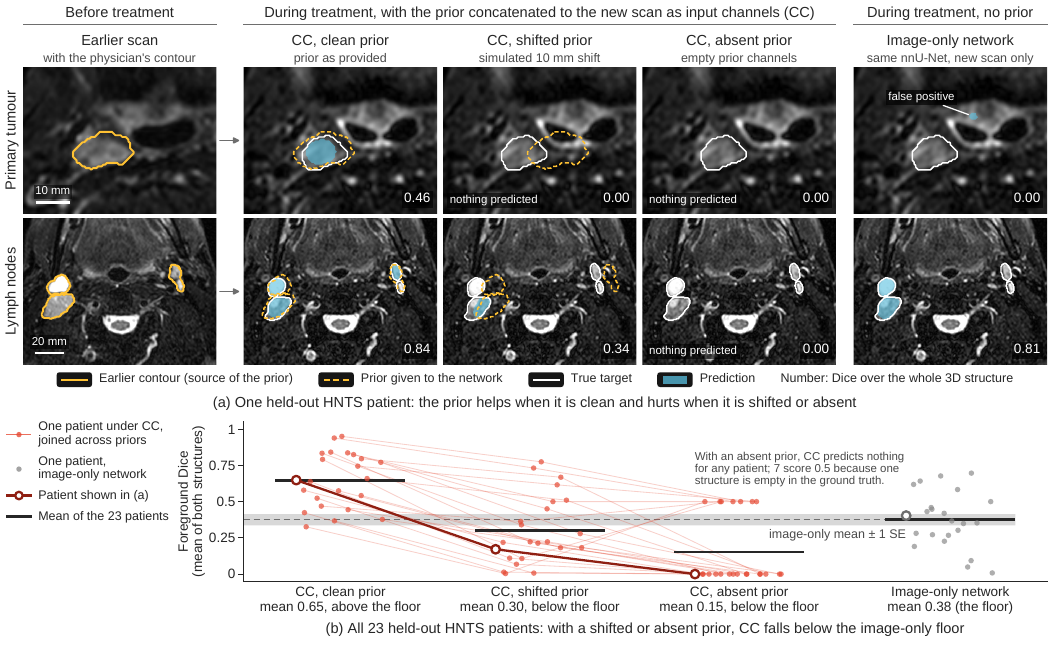}
  \caption{Why the reliability of the prior matters, on one held-out HNTS patient and on the full HNTS test set. \emph{(a)} Rows show the two target structures, each at the axial slice where its ground truth is largest. Left: the pre-treatment scan with the physician's contour, which is registered to the mid-treatment scan and serves as the prior. Middle: \ours{}-CC on the mid-treatment scan with the prior as provided, after a simulated $10$\,mm shift, and with empty prior channels. Right: the image-only nnU-Net. Numbers are the patient's 3D Dice for the structure of the row. With the clean prior, CC finds the primary tumour that the image-only network misses ($0.46$ vs.\ $0.00$); with the shifted prior it loses most of the lymph nodes that the image-only network finds ($0.34$ vs.\ $0.81$); with the absent prior it predicts nothing. The patient is the one whose four FG Dice values lie closest to the four dataset means. \emph{(b)} FG Dice of all $23$ held-out HNTS patients in the same four settings; a line joins one patient across the three prior states. Bars are the means of Tables~\ref{tab:main_results} and~\ref{tab:robustness} ($0.648$, $0.302$, $0.152$; image-only $0.376$), and the band is the image-only mean $\pm$ one patient-level standard error ($0.039$). CC exceeds the image-only floor by $0.27$ Dice with a clean prior and falls below it by $0.07$ and $0.22$ with a shifted and an absent prior. With empty prior channels CC predicts no foreground voxel for any patient; a patient then scores $0.5$ if one of the two structures is empty in the ground truth.}
  \label{fig:motivation}
\end{figure*}

Figure~\ref{fig:motivation} illustrates the safety-floor problem that motivates the design space, using the HNTS runs reported in Tables~\ref{tab:main_results} and~\ref{tab:robustness}.

\section{Benchmark Definitions}
\label{app:datasets}

Table~\ref{tab:datasets} summarizes the three benchmarks used throughout: provenance, segmentation task, patient- or case-level split sizes, the source of the mask prior, and the nnU-Net v2 plan used for each.
All priors are physician-drawn contours from an earlier time point of the same patient, never a model output. On Pancreas and GBM the prior is the clinical contour of the previous (GBM: previous selected) fraction, aligned to the current scan by the image header only, without registration; on HNTS it is the challenge's pre-treatment contour registered to the mid-treatment scan. Scored directly as a prediction on the test cases that have one, the prior reaches FG Dice $0.632$ (Pancreas), $0.600$ (HNTS), and $0.820$ (GBM); Appendix~\ref{app:prior_asis} gives the full prior-as-is results.

\begin{table*}[t]
  \centering
  \scriptsize
  \setlength{\tabcolsep}{3pt}
  \renewcommand{\arraystretch}{0.92}
  \begin{tabular}{@{}llllll@{}}
    \toprule
    \textbf{Benchmark} & \textbf{Provenance} & \textbf{Task} & \textbf{Split (tr/val/test)} & \textbf{Prior type} & \textbf{Plan} \\
    \midrule
    Pancreas & institutional & 4-class GI OAR & 74 / 15 / 17 pat. & previous-fraction mask & default \\
    HNTS    & public~\citep{wahid2024hnts} & midRT GTVp/GTVn & 105 / 22 / 23 cases & registered pre-tr.\ mask & default \\
    GBM     & institutional & 2-class longit.\ & 20 / 6 / 6 pat. & previous-fraction mask & tuned$^{\dagger}$ \\
    \bottomrule
  \end{tabular}
  \\\smallskip\footnotesize{$^{\dagger}$Tuned GBM plan: batch $4$, patch $96{\times}128{\times}128$, Dice-weighted loss.}
  \caption{Fixed benchmark definitions. Splits are at the patient or case level depending on the dataset's natural unit.}
  \label{tab:datasets}
\end{table*}

\section{Per-Class Results}
\label{app:perclass}

Table~\ref{tab:perclass} reports per-class held-out Dice for the \ours{} family and image-only reference, complementing the foreground means in Table~\ref{tab:main_results}. Pancreas covers four GI organs (colon, duodenum, small bowel, stomach); HNTS separates GTVp from GTVn; and GBM separates tumor from resection cavity.

\begin{table*}[t]
  \centering
  \renewcommand{\arraystretch}{0.92}
  \footnotesize
  \setlength{\tabcolsep}{3pt}

  \begin{tabular}{@{}lcccccccc@{}}
    \toprule
    & \multicolumn{4}{c}{\textbf{Pancreas}} & \multicolumn{2}{c}{\textbf{HNTS}} & \multicolumn{2}{c}{\textbf{GBM}} \\
    \cmidrule(lr){2-5} \cmidrule(lr){6-7} \cmidrule(lr){8-9}
    \textbf{Method} & Colon & Duod. & Sm. Bowel & Stomach & GTVp & GTVn & Tumor & Cavity \\
    \midrule
    nnU-Net (no prior, ref.)  & $0.9127$ & $0.8415$ & $0.8501$ & $0.9397$ & $0.1822$ & $0.5688$ & $0.6303$ & $0.6769$ \\
    HeMIS (ours, adapted)     & $0.9140$ & $0.8379$ & $0.8526$ & $0.9391$ & $0.4857$ & $0.7133$ & $0.6678$ & $0.6932$ \\
    mmFormer (ours, adapted)  & $0.9133$ & $0.8409$ & $0.8510$ & $0.9397$ & $0.4176$ & $0.7052$ & $0.6567$ & $0.6219$ \\
    RFNet (ours, adapted)     & $0.9131$ & $0.8385$ & $0.8488$ & $0.9384$ & $0.5001$ & $0.7118$ & $0.7003$ & $0.6247$ \\
    DW-Adapter (ours, adapted)& $0.9117$ & $0.8403$ & $0.8494$ & $0.9400$ & $0.4557$ & $0.7579$ & $0.7154$ & $0.6658$ \\
    \ours{}-CC                & $0.9137$ & $\bm{0.8464}$ & $\bm{0.8573}$ & $0.9384$ & $\bm{0.5051}$ & $\bm{0.7905}$ & $\bm{0.8028}$ & $\bm{0.8105}$ \\
    \ours{}-BDE               & $\bm{0.9144}$ & $0.8423$ & $0.8519$ & $\bm{0.9401}$ & $0.3824$ & $0.7058$ & $0.6713$ & $0.6584$ \\
    \ours{}-DRG               & $\bm{0.9144}$ & $0.8430$ & $0.8570$ & $0.9395$ & $0.4659$ & $0.7438$ & $0.7135$ & $0.6752$ \\
    \bottomrule
  \end{tabular}
  \caption{Per-class held-out Dice on Pancreas (colon / duodenum / small bowel / stomach), HNTS (GTVp / GTVn), and GBM (Tumor / Cavity). Foreground means are reported in Table~\ref{tab:main_results}. Bold: best per dataset and metric; ties jointly bolded.}
  \label{tab:perclass}
\end{table*}

On Pancreas, per-organ spreads are small (at most $0.008$ Dice between any two \ours{} variants on every organ), matching the ceiling-saturated main result. On HNTS, CC achieves the highest Dice on both target classes; among reliability-aware methods, RFNet is higher than DRG on GTVp ($0.500$ vs.\ $0.466$), DW-Adapter is higher than DRG on GTVn ($0.758$ vs.\ $0.744$), and BDE trails on both classes. On GBM, CC achieves the highest Dice on both classes; among the remaining prior-conditioned methods, DW-Adapter is strongest on Tumor ($0.715$), HeMIS is strongest on Cavity ($0.693$), and DRG is competitive on both ($0.714$ / $0.675$). The per-class structure is consistent with the foreground-mean ranking in Table~\ref{tab:main_results}.

\section{Multi-Split Confirmation}
\label{app:multisplit}

We confirm the primary-split rankings against across-partition variability on all three benchmarks using three pre-committed patient-level partitions (seeds $\{42,17,99\}$), with the partition assignments frozen before retraining. All three \ours{} variants are retrained on each partition and evaluated on that partition's held-out test patients under the same five-corruption sweep as Table~\ref{tab:robustness}; the seed-17 and seed-99 test sets are disjoint from the primary split at the patient level. We first give the GBM details (Table~\ref{tab:multisplit_d5}), then the Pancreas and HNTS confirmation (Table~\ref{tab:multiseed_d1d2}). Because the image-only reference is retrained per partition, the GBM floor here ($0.680$, averaged over the three splits) differs from the primary held-out floor of $0.6536$ used for the main violation counts; the reproduced \emph{ranking}, not the absolute floor, is the object of this confirmation.

\begin{table*}[t]
  \centering
  \footnotesize
  \setlength{\tabcolsep}{3pt}

  \renewcommand{\arraystretch}{0.92}
  \begin{tabular}{@{}lcccccc@{}}
    \toprule
    \textbf{Method} & \textbf{Clean} & \textbf{Absence} & \textbf{Shift} & \textbf{Dilation} & \textbf{Erosion} & \textbf{Dropout} \\
    \midrule
    Image-only (ref.)         & $0.680\pm0.023$ & n/a & n/a & n/a & n/a & n/a \\
    HeMIS (ours, adapted)     & $0.669\pm0.013$ & $0.655\pm0.024$ & $0.666\pm0.010$ & $0.671\pm0.008$ & $0.649\pm0.023$ & $0.670\pm0.013$ \\
    mmFormer (ours, adapted)  & $0.661\pm0.032$ & $0.661\pm0.032$ & $0.661\pm0.032$ & $0.661\pm0.032$ & $0.661\pm0.032$ & $0.661\pm0.032$ \\
    \ours{}-CC                & $\bm{0.828\pm0.018}$ & $0.627\pm0.034$ & $0.642\pm0.090$ & $0.622\pm0.007$ & $0.604\pm0.087$ & $\bm{0.725\pm0.033}$ \\
    \ours{}-BDE               & $0.682\pm0.016$ & $0.666\pm0.038$ & $\bm{0.682\pm0.016}$ & $\bm{0.681\pm0.016}$ & $\bm{0.669\pm0.039}$ & $0.682\pm0.016$ \\
    \ours{}-DRG               & $0.710\pm0.014$ & $\bm{0.669\pm0.045}$ & $0.668\pm0.039$ & $0.666\pm0.039$ & $0.663\pm0.043$ & $0.697\pm0.022$ \\
    \bottomrule
  \end{tabular}
  \caption{GBM multi-split confirmation (case-macro Dice; mean $\pm$ std across three patient-level partitions, seeds $\{42, 17, 99\}$). The primary-split ranking from Table~\ref{tab:main_results} reproduces on every split: \ours{}-CC consistently achieves the highest clean-prior Dice; on the MCD summary that includes the clean cell (Eq.~\ref{eq:audc}), \ours{}-DRG ($0.679$) marginally exceeds \ours{}-BDE ($0.677$) and \ours{}-CC ($0.675$). On the unweighted five-corruption mean, \ours{}-BDE ($0.676$) marginally exceeds \ours{}-DRG ($0.673$) and \ours{}-CC ($0.644$); the BDE vs.\ DRG gap on this restricted summary is within case-level noise ($1$\,SE $\approx 0.05$ on $n = 36$). Bold: best per dataset and metric; ties jointly bolded.}
  \label{tab:multisplit_d5}
\end{table*}

\textbf{Pancreas and HNTS.} We repeat the three-partition protocol on Pancreas and HNTS (Table~\ref{tab:multiseed_d1d2}). The rankings reproduce on both. On ceiling-saturated Pancreas the three members cluster within $0.005$ MCD with across-partition std $\le 0.005$. On HNTS the clean-vs-robustness trade-off holds on every partition: CC leads clean Dice while DRG leads robustness (MCD $0.525{\pm}0.015$, above BDE $0.501{\pm}0.035$ and CC $0.401{\pm}0.018$). Crucially, the DRG-over-CC MCD advantage on HNTS reproduces across all three partitions ($0.123$ averaged; $0.122$ on the primary split, Table~\ref{tab:robustness}), so it is not a single-partition artifact; separately, on the primary split the patient-level paired Wilcoxon test gives $p{=}1.3\times10^{-5}$ (Appendix~\ref{app:stat_resolution}). The DRG-vs-BDE MCD gap ($0.024$ over partitions, $0.038$ on the primary split) stays within the across-partition spread and is consistent with the same tests showing BDE and DRG adjacent rather than strictly ordered.

\begin{table*}[t]
  \centering
  \footnotesize
  \setlength{\tabcolsep}{6pt}
  \renewcommand{\arraystretch}{0.95}
  \begin{tabular}{@{}l cc cc@{}}
    \toprule
    & \multicolumn{2}{c}{\textbf{Pancreas}} & \multicolumn{2}{c}{\textbf{HNTS}} \\
    \cmidrule(lr){2-3} \cmidrule(lr){4-5}
    \textbf{Method} & Clean & MCD & Clean & MCD \\
    \midrule
    \ours{}-CC  & $\bm{0.8859}\pm0.0023$ & $0.8776\pm0.0045$ & $\bm{0.6506}\pm0.0204$ & $0.4014\pm0.0180$ \\
    \ours{}-BDE & $0.8824\pm0.0037$ & $\bm{0.8821}\pm0.0038$ & $0.5690\pm0.0402$ & $0.5005\pm0.0351$ \\
    \ours{}-DRG & $0.8830\pm0.0044$ & $0.8816\pm0.0045$ & $0.6148\pm0.0145$ & $\bm{0.5245}\pm0.0152$ \\
    \bottomrule
  \end{tabular}
  \caption{Multi-split confirmation on Pancreas and HNTS (case-macro Dice; mean $\pm$ std across three pre-committed patient-level partitions, seeds $\{42,17,99\}$; each model evaluated on its own partition's held-out test patients). The primary-split ranking reproduces: CC leads clean Dice on both benchmarks; on HNTS, DRG leads MCD above BDE and CC, matching Table~\ref{tab:robustness}. On Pancreas all three cluster within the across-partition spread, as expected in the ceiling regime. Bold: best per dataset and metric; ties jointly bolded.}
  \label{tab:multiseed_d1d2}
\end{table*}

\textbf{GBM.} Across the three GBM splits, the overall clean-plus-corruption mean ranks DRG $>$ BDE $>$ CC, while the clean-only ranking is CC $>$ DRG $>$ BDE. The important pattern is that CC drops from first on clean priors to last after averaging corruptions; DRG and BDE remain close under the corruption averaging window. CC's corruption sensitivity is consistent across partitions: on each non-dropout corruption, DRG narrows the clean-prior deficit by roughly $0.16$ Dice and exceeds CC on average. The external baselines confirm the safety-floor behavior across partitions: HeMIS retains 0.669 clean-prior Dice and stays within 0.02 Dice across all corruption cells on every split, and mmFormer is essentially flat across all six cells on each split (the standard deviation across the three seeds is the dominant source of variation, not the corruption type), consistent with mmFormer's heavily-regularised prior pathway collapsing to image-only behavior under unseen cohorts.

\section{GBM DRG Tuning Study}
\label{app:d5opt}

Table~\ref{tab:d5opt} reports the GBM DRG tuning study summarized in Section~\ref{sec:results}. We trained eight single-axis variants under the matched training protocol on the primary split, each targeting one plausible cause of DRG's clean-prior deficit relative to CC: input concatenation, prior-encoder capacity, stochastic-policy strength, fusion depth, per-pathway learning rate, two-phase scheduling, distillation from a frozen CC teacher, or warm-start from that teacher. The eight variants were pre-specified (one per hypothesis) rather than searched, and all eight are reported here. Their values are held-out test numbers, so this analysis is exploratory: it probes whether single-axis tuning can close the clean-prior gap, and its negative conclusion is not a validation-selected result. No configuration was selected on the test set.

\begin{table*}[t]
  \centering
  \footnotesize
  \setlength{\tabcolsep}{3pt}

  \renewcommand{\arraystretch}{0.92}
  \begin{tabular}{@{}llcccc@{}}
    \toprule
    \textbf{Variant} & \textbf{Hypothesis} & \textbf{Clean} & \textbf{$\Delta$Clean} & \textbf{Mean corr.} & \textbf{Corr.\ Gap} \\
    \midrule
    \ours{}-CC (ref.)      & input-channel fusion (Section~\ref{sec:method})            & $0.8067$ & $+0.112$ & $0.619$ & $-0.188$ \\
    \ours{}-DRG (full)     & multi-resolution dense fusion (Section~\ref{sec:method})   & $0.6943$ & $0$      & $0.634$ & $-0.061$ \\
    \midrule
    Concat              & image enc.\ takes (image $+$ prior) channels                & $0.7207$ & $+0.026$ & $0.655$ & $-0.066$ \\
    Warm                & image enc.\ warm-started from naive teacher                 & $0.7376$ & $+0.043$ & $0.680$ & $-0.057$ \\
    KD                  & KD from frozen naive teacher (no $\tfrac{1}{2}$-width)      & $0.7183$ & $+0.024$ & $0.689$ & $\bm{-0.029}$ \\
    Wide                & full-width prior encoder (denom.\ $1$ vs.\ $4$)             & $0.7389$ & $+0.045$ & $0.689$ & $-0.050$ \\
    MildPol             & mild stochastic policy (drop $0.05$, corrupt $0.10$)        & $0.7247$ & $+0.030$ & $0.646$ & $-0.078$ \\
    PathLR              & $3\times$ LR for prior pathway (param groups)               & $0.7292$ & $+0.035$ & $0.665$ & $-0.065$ \\
    Stage3              & dense fusion at $\{1,2,3\}$ vs.\ $\{1,2\}$                  & $0.7649$ & $+0.071$ & $0.671$ & $-0.094$ \\
    TwoPhase            & clean priors epochs $0$ to $99$, stochastic $100$ to $149$  & $\bm{0.7813}$ & $+0.087$ & $0.612$ & $-0.169$ \\
    \bottomrule
  \end{tabular}
  \caption{GBM DRG tuning study: eight \ours{}-DRG variants targeted at the \ours{}-CC clean-prior gap (primary split). \emph{$\Delta$Clean} is relative to \ours{}-DRG (full, $0.6943$); \emph{Corr.\ Gap} = Mean(5 corruption cells) $-$ Clean (less negative is more robust); see Section~\ref{sec:experiments} for the distinction from MCD. \ours{}-CC (clean $0.8067$, Corr.\ Gap $-0.188$) and \ours{}-DRG (full) are reproduced for reference. Bolded: closest to CC on clean (TwoPhase) and best Corr.\ Gap overall (KD).}
  \label{tab:d5opt}
\end{table*}

The closest clean-prior variant, TwoPhase, narrows the DRG vs.\ CC clean deficit to $0.025$ Dice by training without corruption for the first $100$ epochs, but its Corr.\ Gap worsens to $-0.169$, close to CC's $-0.188$. The best-Corr.\ Gap variant, KD, reaches $-0.029$ but does not close the clean-prior gap. None of the eight variants exceeds CC on clean Dice while also improving robustness, supporting the Pareto-front interpretation in Section~\ref{sec:results}.

\begin{table*}[t]
  \centering
  \renewcommand{\arraystretch}{0.92}
  \footnotesize
  \setlength{\tabcolsep}{3pt}
  \begin{tabular}{@{}llcc@{}}
    \toprule
    \textbf{Variant} & \textbf{What changes} & \textbf{Pancreas Dice} $\uparrow$ & \textbf{HNTS Dice} $\uparrow$ \\
    \midrule
    \rowcolor{ourscol}
    \textbf{\ours{}-DRG (full)}             & (none)                                                      & $\bm{0.8885}$ & $\bm{0.6049}$ \\
    $-$ dense fusion at stages 1, 2          & retains stage-0 8-token attention    & $0.8849$ ($-0.0036$) & $0.4345$ ($\bm{-0.1704}$) \\
    $-$ curriculum $\lambda(t)$             & $\lambda(t) \equiv 1$ from $t = 0$                          & $0.8879$ ($-0.0006$) & $0.5825$ ($-0.0224$) \\
    $-$ reliability auxiliary loss          & $\cL_{\mathrm{rel}}$ weight set to $0$                      & $0.8880$ ($-0.0005$) & $0.5575$ ($-0.0474$) \\
    $-$ stochastic prior policy             & always-clean prior (drop $= 0$, corrupt $= 0$)              & $0.8836$ ($\bm{-0.0049}$) & $0.4627$ ($-0.1422$) \\
    \bottomrule
  \end{tabular}
  \caption{Component ablations of \ours{}-DRG on Pancreas and HNTS. Each row removes one component; parentheses give the change vs.\ full DRG, with the largest drop per benchmark in bold. The ``$-$ dense fusion at stages 1, 2'' variant retains DRG's stage-0 8-token gated cross-attention and is therefore \emph{not} architecturally equivalent to \ours{}-BDE: BDE uses the bottleneck concat-and-project of Eq.~\ref{eq:bde_residual} and has no stage-0 attention. The HNTS row reads $0.4345$ here vs.\ $0.5441$ for standalone BDE in Table~\ref{tab:main_results}, the $\sim$$0.11$ gap reflecting that stage-0 8-token attention alone (without dense fusion at stages~1 and~2 to localize prior information) is a weaker bottleneck operator on HNTS than BDE's identity-init concat-project at the matched budget.}
  \label{tab:ablations}
\end{table*}

\section{GBM Component Ablation}
\label{app:gbm_ablation}

Table~\ref{tab:ablations} removes one DRG component at a time on Pancreas and HNTS. We repeat the same four ablations on GBM (Table~\ref{tab:gbm_ablation}), the benchmark where the clean-vs-robustness tension is largest, and report them in the GBM tuning-study format (Clean, $\Delta$Clean, Mean corruption, Corr.\ Gap) because on GBM the informative signal is the trade-off rather than clean Dice alone. All runs use the matched training protocol on the primary split and the same held-out five-corruption sweep as Table~\ref{tab:robustness}.

\begin{table*}[t]
  \centering
  \footnotesize
  \setlength{\tabcolsep}{3pt}
  \renewcommand{\arraystretch}{0.92}
  \begin{tabular}{@{}llcccc@{}}
    \toprule
    \textbf{Variant} & \textbf{What changes} & \textbf{Clean} & \textbf{$\Delta$Clean} & \textbf{Mean corr.} & \textbf{Corr.\ Gap} \\
    \midrule
    \rowcolor{ourscol}
    \textbf{\ours{}-DRG (full)}       & (none)                                   & $0.6943$ & $0$      & $0.634$ & $-0.061$ \\
    $-$ dense fusion at stages 1, 2   & retains stage-0 attention                & $0.6752$ & $-0.019$ & $0.675$ & $\bm{+0.000}$ \\
    $-$ curriculum $\lambda(t)$       & $\lambda(t)\equiv 1$ from $t=0$           & $0.7756$ & $+0.081$ & $0.679$ & $-0.097$ \\
    $-$ reliability auxiliary loss    & $\cL_{\mathrm{rel}}$ weight $0$           & $0.7415$ & $+0.047$ & $0.701$ & $-0.041$ \\
    $-$ stochastic prior policy       & always-clean prior (drop/corrupt $=0$)   & $\bm{0.7821}$ & $+0.088$ & $0.623$ & $-0.159$ \\
    \bottomrule
  \end{tabular}
  \caption{\ours{}-DRG component ablation on GBM (case-macro Dice, primary split). \emph{$\Delta$Clean} is relative to full DRG ($0.6943$); \emph{Corr.\ Gap} $=$ Mean(5 corruption cells) $-$ Clean (less negative is more robust). Unlike Pancreas and HNTS (Table~\ref{tab:ablations}), on GBM every ablation except dense-fusion removal \emph{raises} clean Dice, because full DRG trades clean-prior accuracy for robustness on this small, non-stationary cohort. Removing the stochastic policy gives the highest clean Dice ($0.7821$) but the worst Corr.\ Gap ($-0.159$, approaching \ours{}-CC's $-0.188$), i.e.\ it reverts to CC-like behavior; removing dense fusion collapses the model to prior-invariant (Corr.\ Gap $\approx 0$, clean $0.6752$). The two largest effects (stochastic policy, dense fusion) match the HNTS ordering in Table~\ref{tab:ablations}, confirming the same two components govern the clean-vs-robustness trade-off across benchmarks.}
  \label{tab:gbm_ablation}
\end{table*}

The GBM ablation reproduces the HNTS finding on the benchmark with the largest headroom: the stochastic prior policy is the dominant robustness mechanism (removing it moves DRG from Corr.\ Gap $-0.061$ to $-0.159$, close to CC), and dense fusion is what lets the model extract clean-prior signal at all (removing it flattens the model to image-only-like behavior). The auxiliary loss and curriculum are secondary, as on Pancreas and HNTS. Because GBM's patient-level $\mathrm{SE}_p{=}0.116$ is large, these differences are reported as clean/robustness trade-off descriptors rather than meaningful-violation counts (Appendix~\ref{app:stat_resolution}).

\section{CC with a Trivial Presence Channel}
\label{app:ccpresence}

\ours{}-BDE's main mechanism beyond input concatenation is a presence switch that selects the image-only branch when the prior is absent ($m{=}0$). We test whether that architectural switch beats the \emph{cheapest possible} presence signal: we augment \ours{}-CC with one extra input channel equal to the per-volume presence indicator $m$ (a constant channel, $1$ where the prior is present in the patch and $0$ where it is absent or dropped), trained under the same stochastic policy as BDE/DRG so that $m$ varies during training, and otherwise identical to CC. Table~\ref{tab:ccpresence} compares MCD and HNTS floor violations against CC, BDE, and DRG.

\begin{table*}[t]
  \centering
  \footnotesize
  \setlength{\tabcolsep}{6pt}
  \renewcommand{\arraystretch}{0.95}
  \begin{tabular}{@{}l cccc@{}}
    \toprule
    \textbf{Method} & \textbf{Pancreas MCD} & \textbf{HNTS MCD} & \textbf{HNTS strict viol.\ (/5)} & \textbf{GBM MCD} \\
    \midrule
    \ours{}-CC                & $0.8836$ & $0.3820$ & $3$ & $0.6500$ \\
    \ours{}-CC $+$ Stoch      & $0.8854$ & $0.4278$ & $1$ & $0.6574$ \\
    \ours{}-CC $+$ presence   & $0.8866$ & $0.4357$ & $2$ & $\bm{0.7072}$ \\
    \ours{}-BDE               & $\bm{0.8869}$ & $0.4661$ & $1$ & $0.6512$ \\
    \ours{}-DRG               & $\bm{0.8869}$ & $\bm{0.5044}$ & $\bm{0}$ & $0.6437$ \\
    \bottomrule
  \end{tabular}
  \caption{\ours{}-CC under the stochastic training policy alone ($+$ Stoch) and with an added trivial per-volume presence channel ($+$ presence), vs.\ CC, BDE, and DRG (case-macro Dice MCD over the six-cell sweep; HNTS strict floor violations out of $5$ corruption cells). Isolating the presence bit from training exposure: relative to $+$ Stoch, the presence channel adds only $0.428{\to}0.436$ MCD on HNTS and does not reduce strict violations ($1{\to}2$), whereas it substantially improves GBM ($0.657{\to}0.707$). Thus stochastic exposure explains most of CC$+$presence's gain over plain CC on HNTS, while an explicit presence signal is particularly useful in the absence-dominated GBM regime, where the trivial channel suffices and exceeds both BDE and DRG. On HNTS it still trails BDE's learned bottleneck fusion with a hard presence switch ($0.436$ vs.\ $0.466$ MCD, $2$ vs.\ $1$ violations). Bold: best per dataset and metric; ties jointly bolded.}
  \label{tab:ccpresence}
\end{table*}

Because CC$+$presence is trained under the stochastic policy, the fair comparison is against CC$+$Stoch rather than clean-trained CC: on HNTS the presence bit adds only $0.428{\to}0.436$ MCD over the stochastic-only control (and one extra strict violation), so most of the gain over plain CC is training exposure, not the presence channel. The presence channel captures the \emph{absence-handling} part of BDE's switch but not its ability to down-weight a prior that is present yet locally wrong. On HNTS (present-yet-wrong priors) the stochastic-plus-presence policy fixes CC's shift-cell collapse ($0.302{\to}0.415$) and lifts the absence cell ($0.152{\to}0.349$), but the absence and erosion cells remain below floor and the MCD still trails BDE and DRG, so BDE outperforms the constant-channel control in this setting, although this comparison does not isolate which BDE component causes the difference. On GBM, where corruption largely amounts to losing the prior, the trivial bit is enough to hold the floor on every cell and even edges out the full reliability-aware members. This is consistent with the regime-dependent design rule: a cheap presence signal closes the absence gap, but present-yet-wrong priors need the reliability-aware fusion that BDE and DRG provide. Appendix~\ref{app:cc_controls} gives every cell of the two policy-trained CC controls.

\section{Severity Sweep}
\label{app:severity}

The main tables apply each corruption at a single severity (shift $10$\,mm, dilation and erosion radius $8$, dropout $75\%$). To confirm that the resulting MCD ordering is representative rather than an artifact of one operating point, we re-run inference for \ours{}-CC, \ours{}-BDE, and \ours{}-DRG at three severities per corruption family on HNTS and GBM (Table~\ref{tab:severity}; mid column reproduces the main-table point). The overall trend is stable across the grid: CC generally degrades more steeply as severity increases and crosses below both reliability-aware members at higher severities (e.g.\ HNTS shift: CC $0.166$ vs.\ DRG $0.341$ at $15$\,mm; GBM shift: CC $0.446$ vs.\ BDE $0.666$ at $15$\,mm), whereas BDE and DRG degrade far more gently and are near-invariant on GBM. CC does not lead at every mild setting (for example, on HNTS erosion at $r{=}4$, CC $0.388$ trails BDE $0.516$ and DRG $0.477$), and BDE and DRG occasionally exchange rank; the sweep therefore supports the overall robustness trend, and the representativeness of the single-severity MCD in Table~\ref{tab:robustness}, rather than a fixed ordering at every severity. Degradation is largely monotone, the sole exception being the GBM erosion cell for CC ($0.561{\to}0.548{\to}0.591$), where CC is the lowest method at every severity.

\begin{table*}[t]
  \centering
  \footnotesize
  \setlength{\tabcolsep}{4pt}
  \renewcommand{\arraystretch}{0.95}
  \begin{tabular}{@{}ll ccc ccc ccc@{}}
    \toprule
    & & \multicolumn{3}{c}{\textbf{\ours{}-CC}} & \multicolumn{3}{c}{\textbf{\ours{}-BDE}} & \multicolumn{3}{c}{\textbf{\ours{}-DRG}} \\
    \textbf{Data} & \textbf{Corruption (low/mid/high)} & lo & mid & hi & lo & mid & hi & lo & mid & hi \\
    \midrule
    \multirow{4}{*}{HNTS}
      & shift ($5$/$10$/$15$\,mm)   & $0.522$ & $0.302$ & $0.166$ & $0.519$ & $0.418$ & $0.328$ & $0.560$ & $0.478$ & $0.341$ \\
      & dilation (r$=4$/$8$/$12$)   & $0.603$ & $0.499$ & $0.415$ & $0.539$ & $0.520$ & $0.503$ & $0.586$ & $0.554$ & $0.529$ \\
      & erosion (r$=4$/$8$/$12$)    & $0.388$ & $0.191$ & $0.152$ & $0.516$ & $0.397$ & $0.391$ & $0.477$ & $0.414$ & $0.412$ \\
      & dropout ($50$/$75$/$90\%$)  & $0.544$ & $0.499$ & $0.254$ & $0.543$ & $0.542$ & $0.540$ & $0.571$ & $0.546$ & $0.523$ \\
    \midrule
    \multirow{4}{*}{GBM}
      & shift ($5$/$10$/$15$\,mm)   & $0.730$ & $0.550$ & $0.446$ & $0.666$ & $0.666$ & $0.666$ & $0.668$ & $0.627$ & $0.617$ \\
      & dilation (r$=4$/$8$/$12$)   & $0.703$ & $0.615$ & $0.514$ & $0.665$ & $0.664$ & $0.664$ & $0.639$ & $0.625$ & $0.619$ \\
      & erosion (r$=4$/$8$/$12$)    & $0.561$ & $0.548$ & $0.591$ & $0.663$ & $0.624$ & $0.624$ & $0.626$ & $0.617$ & $0.619$ \\
      & dropout ($50$/$75$/$90\%$)  & $0.794$ & $0.763$ & $0.703$ & $0.665$ & $0.664$ & $0.664$ & $0.692$ & $0.680$ & $0.658$ \\
    \bottomrule
  \end{tabular}
  \caption{Severity sweep: case-macro foreground Dice at three severities per corruption family (low/mid/high) for the three \ours{} members on HNTS and GBM. The \emph{mid} column reproduces the single-severity point used in Table~\ref{tab:robustness}. CC generally degrades more steeply than the reliability-aware members and crosses below them at higher severities, while BDE and DRG remain comparatively flat; CC does not lead at every mild setting and BDE and DRG occasionally exchange rank, so the sweep supports the overall robustness trend rather than a fixed ordering at every severity.}
  \label{tab:severity}
\end{table*}

\section{Qualitative Comparison Under Prior Corruption}
\label{app:qualitative_corrupted}

\begin{figure*}[t]
  \centering
  \includegraphics[width=0.98\textwidth]{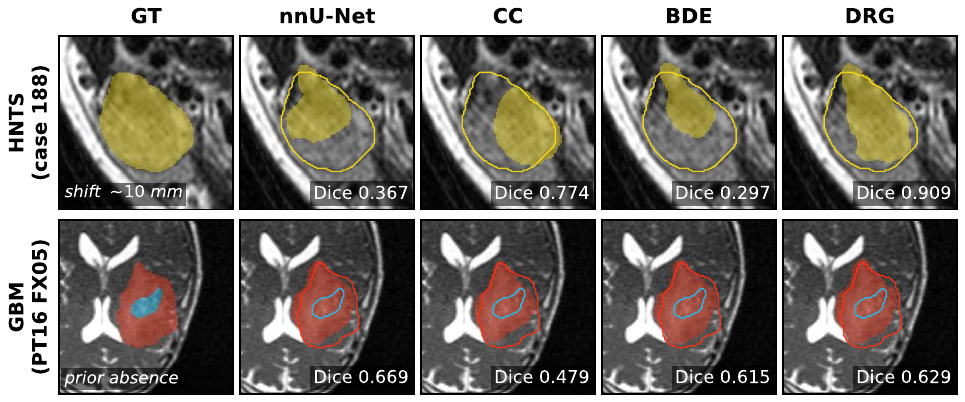}
  \caption{Qualitative comparison under prior corruption (held-out test cases). Columns mirror Figure~\ref{fig:qualitative_clean}. \emph{Top row (HNTS, prior shift\,$\sim\!10$\,mm):} DRG holds within $0.032$ Dice of its clean-prior cell ($0.909$ vs.\ $0.941$); BDE collapses ($0.297$); CC degrades ($0.774$). This illustrates the value of DRG's additional gated fusion under present-yet-locally-wrong priors. \emph{Bottom row (GBM, prior absence):} CC drops below the matched image-only prediction ($0.479$ vs.\ $0.669$), while BDE and DRG stay closer to the floor ($0.615$, $0.629$). Colors match Figure~\ref{fig:qualitative_clean}.}
  \label{fig:qualitative_corrupted}
\end{figure*}

Figure~\ref{fig:qualitative_corrupted} complements the clean-prior examples in Figure~\ref{fig:qualitative_clean} with two corruption regimes: prior shift, which evaluates present-yet-locally-wrong priors, and prior absence, which tests the $m=0$ fallback path.

\section{CC + Stochastic Policy Ablation}
\label{app:cc_stochpol}

To separate architecture from training distribution, we trained \ours{}-CC under the same stochastic prior policy used by BDE and DRG (drop $0.2$ / corrupt $0.3$ / clean $0.5$) and evaluated it on the same five-corruption sweep (Table~\ref{tab:cc_stochpol}). The control keeps the CC architecture unchanged and applies only the training-step policy.

\begin{table*}[t]
  \centering
  \footnotesize
  \setlength{\tabcolsep}{3pt}

  \renewcommand{\arraystretch}{0.92}
  \begin{tabular}{@{}llccccccc@{}}
    \toprule
    \textbf{Dataset} & \textbf{Method} & \textbf{Clean} & \textbf{Absence} & \textbf{Shift} & \textbf{Dilation} & \textbf{Erosion} & \textbf{Dropout} & \textbf{Corr.\ Gap} \\
    \midrule
    \multirow{3}{*}{Pancreas (ref.\ $0.8860$)}
      & \ours{}-CC               & $\bm{0.8889}$ & $0.8808^{\dagger\dagger}$ & $0.8857^{\dagger}$ & $0.8784^{\dagger\dagger}$ & $0.8812^{\dagger\dagger}$ & $0.8867$ & $-0.0064$ \\
      & \ours{}-CC$+$Stoch    & $0.8871$ & $0.8848^{\dagger}$ & $0.8862$ & $0.8851^{\dagger}$ & $0.8849^{\dagger}$ & $0.8845^{\dagger}$ & $-0.0020$ \\
      & \ours{}-DRG              & $0.8885$ & $0.8853^{\dagger}$ & $0.8876$ & $0.8860$ & $0.8857^{\dagger}$ & $0.8885$ & $-0.0019$ \\
    \midrule
    \multirow{3}{*}{HNTS (ref.\ $0.3755$)}
      & \ours{}-CC               & $\bm{0.6478}$ & $0.1522^{\dagger\dagger}$ & $0.3024^{\dagger\dagger}$ & $0.4990$ & $0.1914^{\dagger\dagger}$ & $0.4991$ & $-0.3190$ \\
      & \ours{}-CC$+$Stoch    & $0.5413$ & $0.3543^{\dagger}$ & $0.4131$ & $0.4645$ & $0.4031$ & $0.3907$ & $-0.1362$ \\
      & \ours{}-DRG              & $0.6049$ & $0.4287$ & $0.4783$ & $0.5544$ & $0.4137$ & $0.5461$ & $-0.1207$ \\
    \midrule
    \multirow{3}{*}{GBM (ref.\ $0.6536$)}
      & \ours{}-CC               & $\bm{0.8067}$ & $0.6181^{\dagger}$ & $0.5501^{\dagger\dagger}$ & $0.6147^{\dagger}$ & $0.5477^{\dagger\dagger}$ & $0.7629$ & $-0.1880$ \\
      & \ours{}-CC$+$Stoch    & $0.7269$ & $0.6392^{\dagger}$ & $0.6416^{\dagger}$ & $0.6508^{\dagger}$ & $0.6381^{\dagger}$ & $0.6480^{\dagger}$ & $-0.0834$ \\
      & \ours{}-DRG              & $0.6943$ & $0.6187^{\dagger}$ & $0.6274^{\dagger}$ & $0.6250^{\dagger}$ & $0.6173^{\dagger}$ & $0.6797$ & $-0.0506$ \\
    \bottomrule
  \end{tabular}
  \caption{\ours{}-CC$+$Stoch corruption sweep (case-macro Dice; held-out test set, matched training schedule). The architecture is unchanged from \ours{}-CC; only the training distribution is changed (drop $0.2$ / corrupt $0.3$ / clean $0.5$, identical to BDE/DRG). Rows for \ours{}-CC and \ours{}-DRG are reproduced from Table~\ref{tab:robustness} for direct comparison. \emph{Corr.\ Gap} $=$ Mean(5 corruption cells) $-$ Clean. $^{\dagger}$ below floor (any margin); $^{\dagger\dagger}$ below floor by $> 1$ SE. Bold: best per dataset and metric; ties jointly bolded.}
  \label{tab:cc_stochpol}
\end{table*}

\textbf{Findings.} The stochastic policy improves CC's corruption gap (Corr.\ Gap, the signed mean corruption-cell Dice minus clean Dice; HNTS $-0.319 \to -0.136$; GBM $-0.188 \to -0.083$) but reduces clean Dice (HNTS $-0.107$, GBM $-0.080$, Pancreas $-0.002$). On HNTS and GBM, CC$+$Stoch remains slightly less robust than DRG; on HNTS it also falls below DRG on clean Dice, while on GBM its clean-prior margin over DRG narrows substantially. The result supports a two-factor explanation: training distribution matters, but architecture still contributes at the corrupted-prior end.

\section{Efficiency Comparison}
\label{app:efficiency}

Table~\ref{tab:efficiency} reports parameters, MACs, and latency at each dataset's plan patch size, supporting the efficiency claims in the main text.

\begin{table*}[t]
  \centering
  \scriptsize
  \setlength{\tabcolsep}{2.5pt}

  \renewcommand{\arraystretch}{0.92}
  \begin{tabular}{@{}llrrrrr@{}}
    \toprule
    \textbf{Dataset (patch)} & \textbf{Method} & \textbf{Params (M)} $\downarrow$ & \textbf{MACs (G)} $\downarrow$ & \textbf{fp32 lat.\ (ms)} $\downarrow$ & \textbf{fp16 lat.\ (ms)} $\downarrow$ & \textbf{fp32 mem.\ (MiB)} $\downarrow$ \\
    \midrule
    \multirow{6}{*}{Pancreas (56$\times$192$\times$192)}
        & nnU-Net (no prior, ref.) & $30.71$ & $614.6$ & $16.7$ & $14.8$ & $2184$ \\
        & \ours{}-CC               & $30.71$ ($+0.001$) & $617.0$ ($+0.4\%$) & $16.9$ ($+1\%$) & $15.0$ ($+2\%$) & $2216$ ($+1.5\%$) \\
        & \ours{}-BDE              & $31.71$ ($+1.0$M)  & $626.2$ ($+1.9\%$) & $21.1$ ($+27\%$) & $19.6$ ($+33\%$) & $2325$ ($+6.5\%$) \\
        & \ours{}-DRG              & $32.85$ ($+2.1$M)  & $644.5$ ($+4.9\%$) & $22.2$ ($+34\%$) & $20.8$ ($+41\%$) & $2361$ ($+8.1\%$) \\
        & HeMIS (ours, adapted)    & $31.81$ ($+1.1$M)  & $626.2$ ($+1.9\%$) & $20.9$ ($+26\%$) & $19.4$ ($+32\%$) & $2358$ ($+8.0\%$) \\
        & mmFormer (ours, adapted) & $34.22$ ($+3.5$M)  & $626.8$ ($+2.0\%$) & $21.3$ ($+29\%$) & $19.6$ ($+33\%$) & $2367$ ($+8.4\%$) \\
    \midrule
    \multirow{6}{*}{HNTS (48$\times$224$\times$192)}
        & nnU-Net (no prior, ref.) & $30.70$ & $614.5$ & $16.6$ & $14.7$ & $2216$ \\
        & \ours{}-CC               & $30.70$ ($+0.0$)   & $615.7$ ($+0.2\%$) & $16.7$ ($+0\%$) & $14.9$ ($+1\%$) & $2232$ ($+0.7\%$) \\
        & \ours{}-BDE              & $31.71$ ($+1.0$M)  & $625.8$ ($+1.8\%$) & $21.0$ ($+27\%$) & $19.5$ ($+32\%$) & $2341$ ($+5.7\%$) \\
        & \ours{}-DRG              & $32.85$ ($+2.1$M)  & $644.1$ ($+4.8\%$) & $22.2$ ($+34\%$) & $20.8$ ($+41\%$) & $2346$ ($+5.9\%$) \\
        & HeMIS (ours, adapted)    & $31.81$ ($+1.1$M)  & $625.8$ ($+1.8\%$) & $20.9$ ($+26\%$) & $19.3$ ($+32\%$) & $2341$ ($+5.7\%$) \\
        & mmFormer (ours, adapted) & $34.22$ ($+3.5$M)  & $626.3$ ($+1.9\%$) & $21.2$ ($+28\%$) & $19.5$ ($+33\%$) & $2350$ ($+6.1\%$) \\
    \midrule
    \multirow{6}{*}{GBM (96$\times$128$\times$128)}
        & nnU-Net (no prior, ref.) & $30.79$ & $399.6$ & $12.3$ & $10.5$ & $1613$ \\
        & \ours{}-CC               & $30.79$ ($+0.002$) & $402.3$ ($+0.7\%$) & $12.5$ ($+1\%$) & $10.8$ ($+3\%$) & $1625$ ($+0.7\%$) \\
        & \ours{}-BDE              & $31.79$ ($+1.0$M)  & $406.7$ ($+1.8\%$) & $15.9$ ($+29\%$) & $13.9$ ($+33\%$) & $1693$ ($+5.0\%$) \\
        & \ours{}-DRG              & $32.94$ ($+2.1$M)  & $413.7$ ($+3.5\%$) & $16.7$ ($+36\%$) & $15.2$ ($+45\%$) & $1697$ ($+5.2\%$) \\
        & HeMIS (ours, adapted)    & $31.90$ ($+1.1$M)  & $406.7$ ($+1.8\%$) & $15.7$ ($+28\%$) & $13.9$ ($+33\%$) & $1693$ ($+5.0\%$) \\
        & mmFormer (ours, adapted) & $34.30$ ($+3.5$M)  & $406.9$ ($+1.8\%$) & $16.0$ ($+30\%$) & $14.1$ ($+35\%$) & $1702$ ($+5.5\%$) \\
    \bottomrule
  \end{tabular}
  \\\smallskip\footnotesize{Percentages in parentheses are relative to the image-only nnU-Net (no prior) reference row for that dataset.}
  \caption{Parameters, multiply-accumulates (MACs) per forward pass, and median forward-pass latency on a single NVIDIA H200 GPU (50 iterations, 5 warmup) at the dataset's plan patch size, and peak GPU memory allocated during one fp32 forward pass (batch 1, \texttt{torch.cuda.max\_memory\_allocated}; memory depends only on the architecture and the patch). The parameter, MAC, and latency measurement protocol is in the code repository.}
  \label{tab:efficiency}
\end{table*}

CC is effectively parameter-equivalent to image-only nnU-Net, adding only first-layer weights for the prior channels and $\le 0.7\%$ MACs. BDE adds about $1.0$M parameters for the quarter-width prior encoder and bottleneck projection, with roughly $27$ to $29\%$ fp32 latency overhead ($32$ to $33\%$ at fp16). DRG adds another $\sim 1.1$M parameters and a further $\sim 7$ fp32 latency percentage points ($34$ to $36\%$ total, rising to $41$ to $45\%$ at fp16) for stage-0 attention and dense fusion. HeMIS lies in the BDE neighborhood ($+1.1$M parameters, $+1.8$\% MACs, $+26$ to $+28$\% latency): the moment-fusion block is dominated by the quarter-width prior encoder. mmFormer's bottleneck transformer adds the most parameters ($+3.5$M, embedding dim $256$ with depth-$1$ intra- and inter-modal blocks) while still staying within $30$\% latency of the image-only baseline, because the transformer cost is amortized against the much larger convolutional backbone. Peak fp32 memory grows by $0.7$ to $1.5\%$ for CC, $5.0$ to $6.5\%$ for BDE, and $5.2$ to $8.1\%$ for DRG, far less than the latency overhead.

\section{External Baseline Comparison: RFNet-Style Region-Aware Fusion}
\label{app:rfnet}

We adapt RFNet~\citep{ding2021rfnet}, a region-aware fusion network for binary missing-modality segmentation, by treating $(\bm{x}, \bm{p})$ as a two-modality input where the prior modality may be absent. The adaptation preserves RFNet's core design intent: binary modality presence, region-level fusion, and modality-invariant feature learning.
\begin{itemize}
  \item \textbf{Region-aware bottleneck fusion.} At the deepest scale, the prior bottleneck $\bm{F}_{\mathrm{pri}}$ is projected to the image dimensionality through a zero-initialized $1{\times}1{\times}1$ convolution, region-pooled to a $4{\times}4{\times}4$ grid, and broadcast back to the image bottleneck via trilinear upsampling: $\bm{F}_{\mathrm{fused}} = \bm{F}_{\mathrm{img}} + m \cdot \mathrm{Up}(\mathrm{Pool}_{4{\times}4{\times}4}(\mathrm{Proj}(\bm{F}_{\mathrm{pri}})))$, where $m \in \{0, 1\}$ is the per-volume binary modality-presence indicator. The region grid carries each modality's regional context independently of voxel-level alignment, which is what RFNet was designed for and is the key contrast with DRG's dense per-voxel reliability gating.
  \item \textbf{Auxiliary reconstruction loss (loss weight $0.1$).} Following RFNet's modality-invariant feature objective, a tiny $1{\times}1{\times}1$ head predicts $\bm{F}_{\mathrm{pri}}$ from $\bm{F}_{\mathrm{img}}$. Loss is computed only on present-prior samples; absent-prior samples are masked out with the per-batch presence vector.
\end{itemize}
\textbf{Training distribution} matches RFNet's binary-modality design point: drop $0.5$, present-clean $0.5$, and no morphological corruption. The inference corruption sweep is therefore in-distribution for absence and dropout but out-of-distribution for shift, dilation, and erosion. This contrast is useful because it tests how a binary-presence fusion method behaves when the prior is present but locally wrong. \textbf{Schedule fairness} is maintained: the matched AdamW/cosine 150-epoch budget is the only schedule used for the baseline.

The adapter is in our code repository. At the same plan patch sizes, the resulting model is parameter-comparable to \ours{}-BDE ($\sim 31.6$\,M vs.\ $\sim 31.7$\,M), so the comparison is at matched scale. Table~\ref{tab:external_robustness} reports its held-out robustness alongside the other external baselines.

\textbf{Findings.} On HNTS, RFNet is effectively tied with DRG on clean Dice ($0.606$ vs.\ $0.605$) and Corr.\ Gap ($-0.126$ vs.\ $-0.121$), and it holds the floor on every corruption cell. On Pancreas, RFNet lies in the ceiling-saturated regime ($0.8847$ clean / $0.8844$ MCD), where the floor of $0.886$ leaves little room to separate methods. On GBM, RFNet has the lowest Corr.\ Gap of the tested methods ($-0.006$) but lower clean Dice than DRG ($-0.032$) and CC ($-0.144$). These results make RFNet a strong external baseline and reinforce the Pareto-front framing. The adaptation retains RFNet's design intent but uses an nnU-Net v2 backbone for schedule fairness; results may differ under RFNet's original recipe.

\section{External Baseline Comparison: DW-Adapter (Rokuss et al.\ 2024 Difference Weighting)}
\label{app:dw}

We adapt the Temporal Difference Weighting (TDW) block of Rokuss et al.~2024 (MICCAI LDTM~\citep{rokuss2024temporal}; upstream code at \url{https://github.com/MIC-DKFZ/Longitudinal-Difference-Weighting} under Apache-2.0) to the adaptive-prior setting. Rokuss et al.\ propose the block for two-image longitudinal MS-lesion segmentation, where it is a strong with-prior fusion baseline. We vendor the canonical block and integrate it into a two-encoder U-Net for the (image, mask-prior) setting.

\textbf{Architectural adaptation.} Rokuss et al.\ use a \emph{shared} encoder for both inputs (current MR and prior MR have matching channel counts). For our setting the prior is a one-hot $K$-channel mask, so we replace the shared encoder with two separate encoders: the standard nnU-Net image encoder, and a $\sim C/4$-width prior encoder identical to the one used by \ours{}-BDE, \ours{}-DRG, and our RFNet adapter. At each U-Net skip resolution the prior-encoder feature is projected to the image-encoder channel dimensionality through a zero-initialized $1{\times}1{\times}1$ convolution, and the canonical DW block~\citep{rokuss2024temporal} is then applied:
\begin{equation}
  \begin{aligned}
  \bm{F}'_l = \bm{F}_l \cdot \mathrm{clamp}_{[-5,5]}\!\big(\mathrm{InstNorm}_l(\bm{F}_l\\
  - \mathrm{Proj}_l(\bm{P}_l) \cdot m)\big) + \bm{F}_l,
  \end{aligned}
  \label{eq:dw_block}
\end{equation}
where $\bm{F}_l$ and $\bm{P}_l$ are the image- and prior-encoder features at skip $l$, $m$ is the per-volume presence indicator, and $\mathrm{clamp}_{[-5,5]}$ is the stability adaptation described below (the clamp reduces to the identity in the canonical $\mathrm{InstNorm}$ output range and is included only to prevent numerical blow-up in degenerate channels). The zero-init projection removes the prior-dependent term at $t = 0$, and presence-mask gating zeroes the projected prior when $m = 0$ so the InstanceNorm reduces to a self-normalization of the image features. This is a prior-independent fallback, not an exact image-only no-op. Training uses the same stochastic prior policy as BDE/DRG (drop $0.2$, corrupt $0.3$, clean $0.5$) under the matched training schedule.

\textbf{Stability adaptation.} The first end-to-end HNTS run produced NaN losses under the matched-budget schedule. With image-and-mask inputs, unlike Rokuss et al.'s image-and-image setting, degenerate channels can produce large InstanceNorm weights. We clamp the normalized weighting to $[-5,5]$ before residual multiplication. The canonical InstanceNorm output is typically $\mathcal{O}(1)$, so the clamp preserves normal signal while preventing numerical blow-up. The retrained model converged with $0$ NaN epochs and $0.6068$ clean Dice on held-out HNTS.

\textbf{Results.} DW-Adapter results appear in Table~\ref{tab:main_results} and Table~\ref{tab:external_robustness}. On HNTS, it differs from DRG by negligible margins ($+0.002$ clean, $+0.004$ MCD; both within $\mathrm{SE}=0.039$). On GBM, it lies between DRG's higher clean-prior Dice and RFNet's tighter Corr.\ Gap. This supports the main design-space interpretation: several fusion mechanisms reach nearby Pareto points, so the contribution is the map of trade-offs rather than a single dominant architecture.

\section{External Baseline Comparison: HeMIS-Style First/Second-Moment Fusion}
\label{app:hemis}

We adapt HeMIS~\citep{havaei2016hemis}, a hetero-modal segmentation network designed to handle binary missing modalities, to the (image, mask-prior) setting under our matched training schedule. HeMIS' core mechanism is to compute the first and second moments (mean and variance) of per-modality encoder features across the set of present modalities at a single fusion layer, and feed the concatenation to the decoder; the fusion is invariant to which modalities are present, and reduces to passing a single modality's features through when only one is available.

\textbf{Architectural adaptation.} The image encoder is the standard nnU-Net~v2 image encoder; the prior encoder is the same $\sim\!\nicefrac{1}{4}$-width pattern used by \ours{}-BDE, \ours{}-DRG, our RFNet adapter, and our DW-Adapter, for parameter parity. At the bottleneck we apply HeMIS' moment fusion as a residual update so the network reduces \emph{exactly} to image-only nnU-Net under absent priors and at initialization. Concretely, let $\bm F_0$ and $\bm P_L$ denote the deepest image and prior bottleneck features, and let $m \in \{0, 1\}$ denote the per-volume presence indicator. The prior is first projected to the image channel dimension through a zero-initialized $1\times1\times1$ convolution, $\bar{\bm P}_L = \mathrm{Conv}_1^{\mathrm{zero}}(\bm P_L)$. We then compute
\begin{equation}
  \bar{\bm \mu} = \tfrac{\bm F_0 + m \cdot \bar{\bm P}_L}{1 + m} - \bm F_0,
  \quad
  \bar{\bm \nu} = \mathrm{ReLU}\!\big(\tfrac{\bm F_0^{\circ 2} + m \cdot \bar{\bm P}_L^{\circ 2}}{1 + m} - \bar{\bm \mu}_{\mathrm{abs}}^{\circ 2}\big),
  \label{eq:hemis_moments}
\end{equation}
where $\bar{\bm \mu}$ is the mean residual (mean minus the image bottleneck), $\bar{\bm \nu}$ is the second central moment (variance) of $\{\bm F_0, m\bar{\bm P}_L\}$ over the present modalities, $\bar{\bm \mu}_{\mathrm{abs}} = (\bm F_0 + m\bar{\bm P}_L)/(1+m)$ is the absolute (non-residual) mean used inside the variance term, and $\circ 2$ denotes elementwise square. The fused bottleneck is
\begin{equation}
  \bm F'_0 = \bm F_0 + \mathrm{Conv}_1^{\mathrm{zero}}\!\left([\bar{\bm \mu}\,;\,\bar{\bm \nu}]\right),
  \label{eq:hemis_residual}
\end{equation}
with the output $1\times1\times1$ projection also zero-initialized, so at $t = 0$ and under $m = 0$ the fusion contribution is exactly zero and $\bm F'_0 = \bm F_0$. The decoder is the standard nnU-Net~v2 decoder with image-encoder skips.

\textbf{Training distribution.} HeMIS targets binary modality presence; we therefore train it under the binary policy used for RFNet (drop $0.5$, present-clean $0.5$, no morphological corruption), under the same matched training schedule. The inference corruption sweep is therefore in-distribution for the absence and dropout cells but out-of-distribution for shift, dilation, and erosion. No official PyTorch reference implementation of HeMIS exists, so the mechanism is re-implemented from \citet{havaei2016hemis}~\S3.1 and is in our code repository.

\textbf{Results.} HeMIS and mmFormer corruption results appear in Table~\ref{tab:external_robustness}. HeMIS clean-prior Dice is $0.886$ on Pancreas, $0.600$ on HNTS, and $0.681$ on GBM (Table~\ref{tab:main_results}). Under the held-out five-corruption sweep, HeMIS holds the image-only safety floor on every Pancreas cell within $1$\,SE (all five are within $0.002$ Dice of the $0.886$ floor; no meaningful violations), and has zero meaningful violations on GBM as well. On HNTS the absence cell drops to $0.360$ (a strict violation $0.015$ Dice below the $0.376$ image-only floor; less than $1$\,SE) and the erosion cell to $0.283$ (a meaningful violation, $0.093$ Dice below the floor); the other three HNTS corruption cells are above floor. Across the three GBM patient-level partitions (Appendix~\ref{app:multisplit}), HeMIS retains $0.669 \pm 0.013$ clean Dice and stays within $0.02$ Dice of clean on every corruption cell, indicating that the moment-fusion mechanism behaves close to image-only under unseen patient cohorts. HeMIS sits in the BDE neighborhood on parameter count ($31.81$M; Appendix~\ref{app:efficiency}), but achieves higher clean-prior Dice than BDE on HNTS ($+0.055$) and GBM ($+0.016$) while remaining safety-floor compliant.

\section{External Baseline Comparison: mmFormer-Style Transformer Fusion}
\label{app:mmformer}

We adapt mmFormer~\citep{zhang2022mmformer}, a multimodal medical transformer for incomplete-multimodal brain-tumor segmentation, to the (image, mask-prior) setting under our matched training schedule. mmFormer's core mechanism at the deepest encoder scale is (i) an \emph{intra-modal} transformer per modality (self-attention over each modality's token grid), followed by (ii) an \emph{inter-modal} transformer on the concatenated token sequence of all modalities, with a learned mask that zeroes tokens of absent modalities. The official 4-modality (FLAIR/T1ce/T1/T2) implementation is at \url{https://github.com/YaoZhang93/mmFormer} (Apache-2.0).

\textbf{Architectural adaptation.} The image encoder is the standard nnU-Net~v2 image encoder; the prior encoder is the same $\sim\!\nicefrac{1}{4}$-width pattern used by all other family members and baselines. At the bottleneck:
\begin{itemize}
  \item Each modality's bottleneck feature is projected to a shared transformer embedding dimension via $1\times1\times1$ convolution and flattened to a token sequence (token count adapts to whatever bottleneck spatial size the dataset's plan produces; no patch-size assumption).
  \item Each modality's token sequence is passed through a per-modality \emph{intra-modal} transformer (one self-attention + feed-forward block).
  \item Prior tokens are multiplied by the per-volume presence indicator $m$ (mmFormer's MaskModal trick), so absent priors contribute zero token energy.
  \item A learnable per-modality embedding is added to each token (we drop spatial positional embeddings to keep the block resolution-invariant across our three datasets).
  \item The concatenated token sequence (image plus presence-gated prior tokens) is processed by a single \emph{inter-modal} transformer.
  \item The two output token halves are concatenated channel-wise, projected back through a zero-initialized $1\times1\times1$ convolution to the image channel dimension, and added residually to the image bottleneck.
\end{itemize}
The prior projection and the residual output projection are both zero-initialized, so at $t = 0$ the residual block is an exact image-only no-op. After training, $m = 0$ removes prior-token information, but the image-token branch can still produce a learned residual through the trained output projection; absence is therefore not an exact image-only fallback unless the complete residual is gated by $m$, which this adapter does not do (it gates only the prior tokens). The transformer uses embedding dimension $256$, $4$ attention heads, MLP ratio $4$, depth $1$ for both the intra- and inter-modal blocks; these are conservative choices that keep the bottleneck transformer cost below the matched-budget envelope of \ours{}-DRG.

\textbf{Training distribution.} mmFormer was designed for binary-subset missing modalities; we therefore train it under the binary policy (drop $0.5$, present-clean $0.5$, no morphological corruption) used by HeMIS and RFNet. The inference corruption sweep is in-distribution for absence and dropout, out-of-distribution for shift/dilation/erosion. We omit mmFormer's auxiliary per-modality decoder heads and its prior-aware multi-scale fusion at every decoder level: these add cost beyond bottleneck fusion and would not isolate the transformer-fusion mechanism for the matched-budget comparison. We retain the canonical mmFormer self-attention and feed-forward block structure; only the bottleneck routing (two modalities, presence gating, zero-init residual) differs. The adapter is in our code repository.

\textbf{Results.} mmFormer clean-prior Dice is $0.886$ on Pancreas, $0.561$ on HNTS, and $0.639$ on GBM (Table~\ref{tab:main_results}). The corruption sweep is striking in a different way from HeMIS: on Pancreas mmFormer holds the floor within $1$\,SE on every cell, and on GBM the six cells (clean plus five corruptions) lie within $0.0002$ Dice of each other, i.e.\ the model exhibits near prior-invariant behavior and corruption is essentially a no-op. On HNTS the absence cell drops to $0.355$ (a strict but not meaningful violation, $0.020$ Dice below the floor) and the erosion cell to $0.331$ (a meaningful violation, $0.045$ Dice below the floor); the other three cells are above floor. Across the three GBM partitions, mmFormer reaches $0.661 \pm 0.032$ across all corruption cells with negligible variation by corruption type, confirming this near prior-invariant behavior. mmFormer is the most parameter-heavy of the four prior-conditioning baselines ($34.22$M, $+3.5$M over image-only) but achieves the lowest clean-prior Dice on HNTS and GBM among external baselines; it is reported here primarily to characterize the transformer-fusion design point under the matched budget rather than as a competitive baseline.

\begin{table*}[t]
  \centering
  \scriptsize
  \setlength{\tabcolsep}{3pt}
  \renewcommand{\arraystretch}{0.92}
  \begin{tabular}{@{}ll cccccc cc c@{}}
    \toprule
    \textbf{Dataset} & \textbf{Method} & \textbf{Clean} & \textbf{Absence} & \textbf{Shift} & \textbf{Dilation} & \textbf{Erosion} & \textbf{Dropout} & $\MCD$ & \textbf{Corr.\ Gap} & \textbf{Str./Mean.} \\
    \midrule
    \multirow{5}{*}{Pancreas (ref.\ $0.8860$)}
      & \ours{}-DRG    & $\bm{0.8885}$ & $\bm{0.8853^{\dagger}}$ & $\bm{0.8876}$ & $\bm{0.8860}$ & $0.8857^{\dagger}$ & $\bm{0.8885}$ & $\bm{0.8869}$ & $-0.0019$ & $\bm{2 / 0}$ \\
      & HeMIS          & $0.8859$ & $0.8848^{\dagger}$ & $0.8858^{\dagger}$ & $0.8844^{\dagger}$ & $0.8858^{\dagger}$ & $0.8859^{\dagger}$ & $0.8854$ & $-0.0006$ & 5 / 0 \\
      & mmFormer       & $0.8862$ & $\bm{0.8853^{\dagger}}$ & $0.8862$ & $0.8853^{\dagger}$ & $\bm{0.8863}$ & $0.8862$ & $0.8859$ & $\bm{-0.0004}$ & $\bm{2 / 0}$ \\
      & RFNet          & $0.8847$ & $0.8837^{\dagger}$ & $0.8847^{\dagger}$ & $0.8833^{\dagger}$ & $0.8850^{\dagger}$ & $0.8849^{\dagger}$ & $0.8844$ & $\bm{-0.0004}$ & 5 / 0 \\
      & DW-Adapter     & $0.8853$ & $0.8821^{\dagger\dagger}$ & $0.8844^{\dagger}$ & $0.8836^{\dagger}$ & $0.8824^{\dagger\dagger}$ & $0.8852^{\dagger}$ & $0.8838$ & $-0.0018$ & 5 / 2 \\
    \midrule
    \multirow{5}{*}{HNTS (ref.\ $0.3755$)}
      & \ours{}-DRG    & $0.6049$ & $\bm{0.4287}$ & $0.4783$ & $0.5544$ & $0.4137$ & $0.5461$ & $0.5044$ & $-0.121$ & $\bm{0 / 0}$ \\
      & HeMIS          & $0.5995$ & $0.3603^{\dagger}$ & $0.4696$ & $0.5403$ & $0.2830^{\dagger\dagger}$ & $0.5987$ & $0.4752$ & $-0.150$ & 2 / 1 \\
      & mmFormer       & $0.5614$ & $0.3552^{\dagger}$ & $0.4377$ & $0.5163$ & $0.3305^{\dagger\dagger}$ & $0.5771$ & $0.4630$ & $\bm{-0.118}$ & 2 / 1 \\
      & RFNet          & $0.6060$ & $0.3945$ & $\bm{0.5110}$ & $0.5048$ & $0.3875$ & $\bm{0.6037}$ & $0.5012$ & $-0.126$ & $\bm{0 / 0}$ \\
      & DW-Adapter     & $\bm{0.6068}$ & $0.3843$ & $0.4702$ & $\bm{0.5586}$ & $\bm{0.4392}$ & $0.5935$ & $\bm{0.5088}$ & $\bm{-0.118}$ & $\bm{0 / 0}$ \\
    \midrule
    \multirow{5}{*}{GBM (ref.\ $0.6536$)}
      & \ours{}-DRG    & $\bm{0.6943}$ & $0.6187^{\dagger}$ & $0.6274^{\dagger}$ & $0.6250^{\dagger}$ & $0.6173^{\dagger}$ & $0.6797$ & $0.6437$ & $-0.061$ & 4 / 0 \\
      & HeMIS          & $0.6805$ & $0.6269^{\dagger}$ & $\bm{0.6732}$ & $\bm{0.6808}$ & $0.6272^{\dagger}$ & $\bm{0.6821}$ & $\bm{0.6618}$ & $-0.022$ & $\bm{2 / 0}$ \\
      & mmFormer       & $0.6393$ & $0.6394^{\dagger}$ & $0.6393^{\dagger}$ & $0.6393^{\dagger}$ & $0.6394^{\dagger}$ & $0.6393^{\dagger}$ & $0.6393$ & $\bm{+0.000}$ & 5 / 0 \\
      & RFNet          & $0.6625$ & $\bm{0.6493^{\dagger}}$ & $0.6632$ & $0.6613$ & $\bm{0.6490^{\dagger}}$ & $0.6626$ & $0.6580$ & $-0.006$ & $\bm{2 / 0}$ \\
      & DW-Adapter     & $0.6906$ & $0.6338^{\dagger}$ & $0.6497^{\dagger}$ & $0.6460^{\dagger}$ & $0.6333^{\dagger}$ & $0.6730$ & $0.6544$ & $-0.044$ & 4 / 0 \\
    \bottomrule
  \end{tabular}
  \caption{All four external prior-conditioning baselines under the same five-corruption sweep used in Table~\ref{tab:robustness}, with the \ours{}-DRG row reproduced from that table for direct comparison. Cells are case-macro foreground Dice; ``ref.'' is the image-only floor for that dataset. $^{\dagger}$ denotes any below-floor drop and $^{\dagger\dagger}$ a drop larger than one case-level SE ($n{=}85$/$23$/$36$ on Pancreas/HNTS/GBM, giving SE $0.003$/$0.039$/$0.047$). $\MCD$ averages the clean and five corruption cells; \emph{Corr.\ Gap} is the mean of the five corruption cells minus clean (a different formula from $\MCD$; see Section~\ref{sec:experiments}). \emph{Str./Mean.}: strict / meaningful floor violations out of the $5$ corruption cells; headline counts in the text use the patient-level $\mathrm{SE}_p$ (Appendix~\ref{app:stat_resolution}), while the $\dagger\dagger$ marks here use the case-level $\mathrm{SE}_n$. Bold marks the best method per dataset and column.}
  \label{tab:external_robustness}
\end{table*}

\section{Statistical Resolution: Patient-Level Standard Error}
\label{app:stat_resolution}

This appendix examines how the patient-level standard error affects the headline meaningful-violation counts. The high-level finding is that several Pancreas ``meaningful'' violations sit within the patient-level SE band rather than below it.

\textbf{Patient-level standard error.} For datasets with multiple time-points per patient (Pancreas: 5 fractions per patient; GBM: 6 volumes per patient), the per-fraction observations share anatomy and acquisition protocol, so independence across fractions is not a defensible assumption. A more conservative estimate treats each patient, not each case, as one independent unit: $\mathrm{SE}_p$ divides the case-level standard deviation of the image-only reference Dice by the square root of the number of test patients rather than cases. The resulting $\mathrm{SE}_p$ values (Pancreas $0.007$, HNTS $0.039$, GBM $0.116$) replace the per-case $\mathrm{SE}_n$ values that anchor the dagger annotations in Tables~\ref{tab:robustness} and~\ref{tab:external_robustness}. Under $\mathrm{SE}_p$:
\begin{itemize}
  \item \emph{Pancreas:} CC's Absence and Erosion cells (margins $0.0052$ and $0.0048$ below floor) collapse to ``strict but not meaningful'' since both are below $\mathrm{SE}_p{=}0.007$, but the Dilation cell (margin $0.0076$) sits just above $\mathrm{SE}_p$ and remains meaningful. CC's $8$-of-$15$ case-level meaningful violations thus reduce to the $4$ of $15$ reported in the abstract (HNTS $3$; Pancreas dilation $1$) under the patient-level $\mathrm{SE}_p$; the dilation cell is a boundary case ($0.0076$ vs $0.007$).
  \item \emph{GBM:} CC's $2$ case-level meaningful violations (Shift, Erosion) drop by $\approx 0.10$ Dice, less than $\mathrm{SE}_p{=}0.116$, so at the patient level they are strict but not meaningful; GBM therefore contributes no patient-level meaningful violations.
  \item \emph{HNTS:} $\mathrm{SE}_p = \mathrm{SE}_n$ by construction (each case is one patient), so the case-level analysis is unchanged.
\end{itemize}
\textbf{Alternative patient-level estimate.} The standard error of the per-patient mean Dice (each patient's cases averaged first) is $0.0045$ on Pancreas, $0.040$ on HNTS, and $0.127$ on GBM. With it, CC's Pancreas absence and erosion margins ($0.0052$ and $0.0048$) also exceed one SE, so CC has $6$ meaningful violations instead of $4$, while BDE and DRG have none under either estimate. The headline counts use $\mathrm{SE}_p$ as defined above, which gives the smaller count for CC.

\textbf{Paired significance tests.} To complement the SE-band analysis we run paired one-sided Wilcoxon signed-rank tests over the per-case Dice underlying Table~\ref{tab:robustness}, aggregating each patient's repeated time-points to a single per-patient mean before the test on Pancreas and GBM (HNTS has one case per patient, so the case and patient levels coincide); bootstrap $95\%$ CIs from $10{,}000$ resamples accompany each cell in the logs in our code repository. Three findings anchor the main-text claims. (i)~\emph{Safety floor.} On HNTS ($n{=}23$ patients) CC falls far below the image-only floor on absence ($p{=}0.003$) and erosion ($p{=}0.006$), by margins ($0.22$ and $0.18$ Dice) well beyond one SE, while neither BDE nor DRG has a significantly below-floor cell on Pancreas or HNTS. On Pancreas ($17$ patients) CC's drops are small but consistent across patients, so its absence, dilation, and erosion cells are significantly below the floor under the paired patient-level test ($p{=}0.005$, $0.0002$, and $0.006$), whereas no BDE or DRG cell is ($p>0.35$); under the descriptive one-SE rule only CC's dilation margin exceeds $\mathrm{SE}_p$ ($0.0076$ vs.\ $0.007$), so it is counted as the single Pancreas meaningful violation in the abstract's total of four. GBM ($6$ patients) illustrates why we report magnitude rather than significance for the floor claim: the paired test resolves CC's larger but patient-variable drops as non-significant (absence $p{=}0.16$, erosion $p{=}0.08$), yet flags BDE's two and DRG's four much smaller drops ($0.026$ to $0.036$ Dice) because they are sign-consistent across all six patients, where the smallest attainable one-sided $p$ is $1/2^{6}{=}0.016$. Every one of these GBM margins lies far inside $\mathrm{SE}_p{=}0.116$, so none is a meaningful violation; the sign-consistency result is a statement about direction, not magnitude, and reinforces the patient-level, magnitude-based reporting of GBM violation counts. (ii)~\emph{DRG vs.\ CC.} Under the same patient-clustered test, DRG's mean corruption Dice exceeds CC's on Pancreas ($17$ patients, $p{=}0.010$) and HNTS ($p{=}1.3\times10^{-5}$); on GBM the point estimate favors DRG ($+0.015$ Dice) but the six-patient test is underpowered ($p{=}0.22$), consistent with the small-cohort caveat. (iii)~\emph{DRG vs.\ BDE.} The corruption-mean gap is not significant on any benchmark (HNTS $+0.034$, $p{=}0.15$; Pancreas and GBM $p>0.5$ with GBM nominally favoring BDE), so the $+0.038$ HNTS MCD gap in the main text is a point estimate and BDE/DRG are best read as adjacent safe design points, not a strict ordering. All 54 (dataset $\times$ member $\times$ cell) case-macro means reproduce Tables~\ref{tab:main_results} and~\ref{tab:robustness} within $0.001$.

\textbf{Prior-present stratum.} Restricting Table~\ref{tab:robustness} to the test cases that have a prior (Pancreas $68$ of $85$, GBM $30$ of $36$; every HNTS case has one), with the image-only reference recomputed on the same cases, raises every clean prior-conditioned cell (e.g.\ GBM CC $0.807{\to}0.845$, DRG $0.694{\to}0.713$) and leaves the violation pattern unchanged: BDE and DRG have no drop beyond one $\mathrm{SE}_n$, while CC has three on Pancreas and two on GBM. The cases without a prior therefore do not drive the conclusions.

\section{Matched-Policy Retraining of External Baselines}
\label{app:matched_policy}

The external baselines above are trained under their native binary prior policy (drop $0.5$, present-clean $0.5$, no morphological corruption), then scored on the shift/dilation/erosion cells they never saw in training, whereas BDE and DRG train under the stochastic morphological policy (drop $0.2$, corrupt $0.3$, clean $0.5$). To test whether this training-distribution mismatch, rather than architecture, explains the gap, we retrain HeMIS, mmFormer, and RFNet under the \emph{same} stochastic morphological policy as DRG (identical corruption generator, gated only on the corruption probability) and re-run the held-out sweep. Table~\ref{tab:matched_policy} compares native and matched-policy MCD.

\begin{table}[t]
  \centering
  \scriptsize
  \setlength{\tabcolsep}{4pt}
  \renewcommand{\arraystretch}{0.95}
  \begin{tabular}{@{}ll ccc@{}}
    \toprule
    \textbf{Method} & \textbf{Policy} & \textbf{Pancreas} & \textbf{HNTS} & \textbf{GBM} \\
    \midrule
    \rowcolor{ourscol}
    \ours{}-DRG (ref.) & stochastic & $0.8869$ & $0.5044$ & $0.6437$ \\
    \midrule
    \multirow{2}{*}{HeMIS}    & native  & $0.8854$ & $0.4752$ & $0.6618$ \\
                              & matched & $0.8863$ & $0.4767$ & $0.6489$ \\
    \multirow{2}{*}{mmFormer} & native  & $0.8859$ & $0.4630$ & $0.6393$ \\
                              & matched & $0.8870$ & $0.1343$ & $0.6371$ \\
    \multirow{2}{*}{RFNet}    & native  & $0.8844$ & $0.5012$ & $0.6580$ \\
                              & matched & $0.8864$ & $0.4222$ & $0.6396$ \\
    \bottomrule
  \end{tabular}
  \caption{External baselines under their native binary prior policy vs.\ retrained under DRG's stochastic morphological policy (MCD over the six-cell sweep; higher is more robust). Matched exposure does not close the gap to \ours{}-DRG: on the prior-rich HNTS benchmark it degrades RFNet ($0.501{\to}0.422$) and collapses mmFormer ($0.463{\to}0.134$) while leaving HeMIS essentially unchanged ($0.475{\to}0.477$); Pancreas is ceiling-saturated. No baseline reaches \ours{}-DRG's HNTS MCD ($0.504$) under either policy.}
  \label{tab:matched_policy}
\end{table}

Matched-policy exposure does not close the HNTS gap to DRG. Giving the external fusion mechanisms the identical corrupted-prior exposure that DRG uses does not raise their robustness toward DRG's; on the benchmark where prior conditioning matters most (HNTS, present-yet-wrong priors), it \emph{lowers} their MCD, most dramatically for mmFormer, whose prior pathway collapses under heavy morphological corruption during training, while HeMIS remains approximately unchanged. The reliability-aware structure (presence gating, zero-initialized dense fusion, per-voxel reliability gates) is a plausible reason DRG converts stochastic corrupted-prior exposure into robustness where the moment-fusion, region-fusion, and transformer-fusion baselines do not, either ignoring the extra exposure (HeMIS on Pancreas/GBM) or being destabilized by it (RFNet and mmFormer on HNTS). These results suggest that native-policy mismatch does not by itself explain the observed differences, though this control does not isolate architecture from optimization or method-policy interactions.

\section{Prior As-Is Baseline}
\label{app:prior_asis}

Because a clean prior is often accurate, a natural baseline is to copy it. We score the prior mask itself as the prediction, with the paper's metric code and the same corruption generator and seeds as the model sweeps; a case without a prior is scored as an empty prediction, since its prior channels are empty. ``Shrink'' erodes each class by a physical margin; at $1.5$\,mm in-plane spacing a $1$\,mm shrink removes no voxel on Pancreas and GBM. Table~\ref{tab:prior_asis} gives the results.

Copying the prior is a strong clean-prior baseline where the prior is accurate. CC exceeds it on all three datasets; DRG matches it on HNTS ($0.605$ vs.\ $0.600$) and trails it on GBM, BDE trails it on both, and the unregistered Pancreas prior ($0.506$) trails every model. The copied prior has no safety floor, however: it falls below the image-only floor in all $15$ corruption cells, by $0.05$ to $0.89$ Dice, whereas BDE and DRG never fall more than $0.04$ below it (Table~\ref{tab:robustness}). This is the safety-floor problem in its plainest form: clean-prior accuracy does not show how a method behaves when the prior fails. In the HNTS-MRG challenge metric (mean aggregated Dice over GTVp and GTVn) the prior scores $0.627$ ($0.651$ after a $1$\,mm shrink), below CC, DRG, and BDE ($0.742$, $0.703$, and $0.678$) and above the 150-epoch image-only model ($0.516$).

\begin{table*}[t]
  \centering
  \scriptsize
  \setlength{\tabcolsep}{3pt}
  \renewcommand{\arraystretch}{0.95}
  \begin{tabular}{@{}lccccccccc@{}}
    \toprule
    \textbf{Dataset (floor)} & \textbf{Clean} & \textbf{HD95} & \textbf{Shrink 1\,mm} & \textbf{Shrink 2\,mm} & \textbf{Absence} & \textbf{Shift} & \textbf{Dilation} & \textbf{Erosion} & \textbf{Dropout} \\
    \midrule
    Pancreas ($0.8860$) & $0.5059$ & $17.21$ & $0.5059$ & $0.4912$ & $0.0000$ & $0.4231$ & $0.3370$ & $0.0391$ & $0.2040$ \\
    HNTS ($0.3755$)     & $0.6002$ & $7.43$  & $0.6096$ & $0.5552$ & $0.1522$ & $0.2481$ & $0.2950$ & $0.1872$ & $0.3269$ \\
    GBM ($0.6536$)      & $0.7110$ & $2.75$  & $0.7110$ & $0.6312$ & $0.1667$ & $0.4235$ & $0.4036$ & $0.1892$ & $0.3842$ \\
    \bottomrule
  \end{tabular}
  \caption{Prior as-is: the prior mask scored as the prediction (case-macro foreground Dice over all test cases, as in Tables~\ref{tab:main_results} and~\ref{tab:robustness}; HD95 of the clean prior in mm over the cases where it is defined). Clean-prior Dice of the models for comparison: CC $0.889/0.648/0.807$, BDE $0.887/0.544/0.665$, DRG $0.889/0.605/0.694$ (Pancreas/HNTS/GBM).}
  \label{tab:prior_asis}
\end{table*}

\section{Training Budget: HNTS at 1000 Epochs}
\label{app:budget}

The matched comparison uses a 150-epoch schedule (Section~\ref{sec:exp:protocols}). To test whether the findings hold with a much longer budget, we retrained the image-only reference and the three members on HNTS for $1000$ epochs with the same recipe, changing nothing else (the curriculum rule gives $50$ warmup and $50$ ramp epochs), and the image-only model also with the stock nnU-Net recipe. Over two runs per recipe and both the best-validation and the final checkpoint, the image-only floor rises from $0.376$ to $0.46$--$0.48$ with our recipe and to $0.49$--$0.52$ with the stock recipe; in the challenge's per-class aggregated Dice (GTVp/GTVn) it rises from $0.31/0.72$ to $0.36$--$0.49/0.69$--$0.79$. Table~\ref{tab:budget} compares each member, averaged over its runs at the best-validation checkpoint, with the higher of the two same-recipe floor runs at that checkpoint ($0.479$; the other gives $0.470$). Three further trainings (one image-only, two DRG) diverged to NaN losses under mixed precision; they are excluded and were replaced by the re-runs counted in the table.

The findings hold at 1000 epochs. CC keeps its clean-prior lead ($0.644$) and its failures: it falls $0.33$, $0.17$, and $0.29$ below the floor under absence, shift, and erosion. DRG keeps the best clean-plus-corruption MCD among the members ($0.521$) and is never significantly below the floor when a prior is present; its worst such cell, erosion, is $0.025$ below it. BDE's worst cells, absence and erosion, are $0.057$ below the floor, about one standard error of the 1000-epoch floor ($0.057$). Under absence the two presence-aware members trail the longer-trained floor by $0.06$ to $0.07$, far less than CC.

\begin{table*}[t]
  \centering
  \scriptsize
  \setlength{\tabcolsep}{3pt}
  \renewcommand{\arraystretch}{0.95}
  \begin{tabular}{@{}lcccccccc@{}}
    \toprule
    \textbf{HNTS, 1000 epochs} & \textbf{Runs} & \textbf{Clean} & \textbf{Absence} & \textbf{Shift} & \textbf{Dilation} & \textbf{Erosion} & \textbf{Dropout} & \textbf{MCD} \\
    \midrule
    \ours{}-CC  & 2 & $0.644$ & $0.152$ $(-0.327)$ & $0.307$ $(-0.172)$ & $0.515$ & $0.192$ $(-0.287)$ & $0.563$ & $0.396$ \\
    \ours{}-BDE & 3 & $0.525$ & $0.423$ $(-0.057)$ & $0.472$ $(-0.008)$ & $0.523$ & $0.423$ $(-0.057)$ & $0.529$ & $0.482$ \\
    \ours{}-DRG & 3 & $0.602$ & $0.407$ $(-0.073)$ & $0.476$ $(-0.004)$ & $0.588$ & $0.454$ $(-0.025)$ & $0.597$ & $0.521$ \\
    \bottomrule
  \end{tabular}
  \caption{HNTS at 1000 epochs with the matched recipe otherwise unchanged: case-macro foreground Dice averaged over runs (best-validation checkpoint); in parentheses, the difference to the same-recipe image-only floor ($0.479$) where the member is below it. MCD as in Table~\ref{tab:robustness}.}
  \label{tab:budget}
\end{table*}

\section{Per-Cell Results of the CC Controls}
\label{app:cc_controls}

Table~\ref{tab:cc_controls_full} gives every cell of the two policy-trained CC controls of Appendix~\ref{app:ccpresence}; the ``$+$ presence'' row of Table~\ref{tab:ccpresence} is CC$+$Stoch$+$presence. No cell of either control lies more than one case-level SE below the floor.

\begin{table*}[t]
  \centering
  \scriptsize
  \setlength{\tabcolsep}{3pt}
  \renewcommand{\arraystretch}{0.95}
  \begin{tabular}{@{}llccccccc@{}}
    \toprule
    \textbf{Dataset (floor)} & \textbf{Method} & \textbf{Clean} & \textbf{Absence} & \textbf{Shift} & \textbf{Dilation} & \textbf{Erosion} & \textbf{Dropout} & \textbf{MCD} \\
    \midrule
    \multirow{2}{*}{Pancreas ($0.8860$)} & CC$+$Stoch & $0.8871$ & $0.8848$ & $0.8862$ & $0.8851$ & $0.8849$ & $0.8845$ & $0.8854$ \\
      & CC$+$Stoch$+$presence & $0.8881$ & $0.8858$ & $0.8872$ & $0.8861$ & $0.8859$ & $0.8863$ & $0.8866$ \\
    \midrule
    \multirow{2}{*}{HNTS ($0.3755$)} & CC$+$Stoch & $0.5413$ & $0.3543$ & $0.4131$ & $0.4645$ & $0.4031$ & $0.3907$ & $0.4278$ \\
      & CC$+$Stoch$+$presence & $0.5574$ & $0.3486$ & $0.4146$ & $0.4894$ & $0.3692$ & $0.4352$ & $0.4357$ \\
    \midrule
    \multirow{2}{*}{GBM ($0.6536$)} & CC$+$Stoch & $0.7269$ & $0.6392$ & $0.6416$ & $0.6508$ & $0.6381$ & $0.6480$ & $0.6574$ \\
      & CC$+$Stoch$+$presence & $0.7750$ & $0.6897$ & $0.6891$ & $0.6952$ & $0.6887$ & $0.7053$ & $0.7072$ \\
    \bottomrule
  \end{tabular}
  \caption{Per-cell results of the policy-trained CC controls of Table~\ref{tab:ccpresence} (case-macro foreground Dice; MCD over the six cells, as in Table~\ref{tab:robustness}). The CC$+$Stoch rows repeat Table~\ref{tab:cc_stochpol}.}
  \label{tab:cc_controls_full}
\end{table*}

\section{HD95 Under Corruption}
\label{app:hd95}

Table~\ref{tab:hd95_corr} complements Table~\ref{tab:robustness} with HD95. HD95 is undefined where a model predicts nothing for a class that is present; CC predicts nothing on HNTS without a prior, so its absence cell is omitted. On HNTS every model in the table stays below the image-only HD95 ($42.25$\,mm) in every cell where HD95 is defined.

\begin{table*}[t]
  \centering
  \scriptsize
  \setlength{\tabcolsep}{3pt}
  \renewcommand{\arraystretch}{0.95}
  \begin{tabular}{@{}llcccccc@{}}
    \toprule
    \textbf{Dataset (floor HD95)} & \textbf{Method} & \textbf{Clean} & \textbf{Absence} & \textbf{Shift} & \textbf{Dilation} & \textbf{Erosion} & \textbf{Dropout} \\
    \midrule
    \multirow{5}{*}{Pancreas ($8.33$)} & \ours{}-CC & $8.51$ & $9.65$ & $8.77$ & $9.48$ & $9.59$ & $8.78$ \\
      & \ours{}-BDE & $7.94$ & $8.13$ & $7.95$ & $8.05$ & $8.07$ & $7.95$ \\
      & \ours{}-DRG & $7.84$ & $8.28$ & $7.92$ & $8.21$ & $8.21$ & $7.86$ \\
      & CC$+$Stoch & $8.11$ & $8.34$ & $8.22$ & $8.25$ & $8.32$ & $8.39$ \\
      & CC$+$Stoch$+$presence & $7.93$ & $8.23$ & $8.03$ & $8.12$ & $8.24$ & $8.13$ \\
    \midrule
    \multirow{5}{*}{HNTS ($42.25$)} & \ours{}-CC & $5.44$ & -- & $17.68$ & $12.01$ & $27.37^{\ast}$ & $6.84$ \\
      & \ours{}-BDE & $17.53$ & $34.64$ & $20.75$ & $18.20$ & $27.84$ & $17.47$ \\
      & \ours{}-DRG & $16.62$ & $33.85$ & $20.81$ & $18.43$ & $27.40$ & $17.92$ \\
      & CC$+$Stoch & $26.12$ & $38.27$ & $31.61$ & $24.39$ & $36.05$ & $33.53$ \\
      & CC$+$Stoch$+$presence & $19.43$ & $36.81$ & $25.23$ & $19.57$ & $33.36$ & $24.79$ \\
    \midrule
    \multirow{5}{*}{GBM ($8.74$)} & \ours{}-CC & $3.77$ & $8.79$ & $8.07$ & $8.90$ & $10.74$ & $4.83$ \\
      & \ours{}-BDE & $8.69$ & $10.30$ & $8.51$ & $8.98$ & $10.33$ & $8.72$ \\
      & \ours{}-DRG & $5.65$ & $7.75$ & $8.04$ & $8.86$ & $7.80$ & $5.95$ \\
      & CC$+$Stoch & $6.76$ & $9.39$ & $8.33$ & $9.60$ & $9.43$ & $7.50$ \\
      & CC$+$Stoch$+$presence & $5.37$ & $7.50$ & $7.21$ & $7.48$ & $7.54$ & $7.11$ \\
    \bottomrule
  \end{tabular}
  \caption{HD95 (mm) under each corruption of Table~\ref{tab:robustness}; per case, the mean over classes with a finite HD95, then the mean over the cases where it is defined. $^{\ast}$Defined in $14$ of $23$ cases.}
  \label{tab:hd95_corr}
\end{table*}

\section{Additional Limitations and Future Directions}
\label{app:limitations}
This appendix expands the condensed limitations in the main paper. The design accepts a single one-hot mask prior; extending it to previous images, deformation fields, scribbles, and multimodal priors remains future work. Because an absent prior and a confirmed-empty prior are both represented by $p{=}0$, the fallback cannot use a confirmed-empty prior to suppress false positives. The evaluated corruptions are synthetic and partly overlap the stochastic degradation used during training. They do not capture clinical failures such as non-rigid deformation, partial-volume effects, acquisition changes, intensity artifacts, or errors from an upstream segmentation model, so evaluation on naturally occurring prior failures and independent institutions is needed. DRG's learned gate is an internal modulation signal rather than a calibrated confidence estimate; its calibration and use for failure detection are future work. Matched-policy controls reduce training-distribution mismatch but do not isolate architecture from optimization or method-policy interactions. Prompt-conditioned foundation models (SAM, MedSAM, SegVol) were out of scope, and SwinUNETR served only as an image-only backbone reference.

\end{document}